%% file: main.tex
\documentclass[letterpaper, 10 pt, conference]{ieeeconf}

\IEEEoverridecommandlockouts  %
\usepackage[T1]{fontenc}

\usepackage{amsmath}
\usepackage{amssymb}
\usepackage{graphicx}
\usepackage{booktabs}
\usepackage{multirow}
\usepackage[table]{xcolor}
\usepackage{siunitx}
\usepackage{cite}
\usepackage{url}
\usepackage{tikz}
\usetikzlibrary{arrows.meta,positioning,fit,calc}

\graphicspath{{figs/}}

\ifdefined
  \pdftrailerid{}
\fi

\ifdefined\FINALCHECK
  \DeclareRobustCommand{\pending}[1]{\PackageError{main}{Unresolved \string\pending\space marker}{Remove all pending markers before submission.}}
  \DeclareRobustCommand{\TODO}[1]{\PackageError{main}{Unresolved \string\TODO\space marker}{Remove all TODO markers before submission.}}
\else
  \DeclareRobustCommand{\pending}[1]{\textcolor{red}{\textbf{[PENDING:} #1\textbf{]}}}
  \DeclareRobustCommand{\TODO}[1]{\textcolor{red}{[TODO: #1]}}
\fi

\input{numbers}

\title{\LARGE \bf
DirectDraw: Evaluating Proposal-Free 3D Car Annotation with Vision-Language Models for Detector Training
}

\author{Yumin Han and Dong-Hee Paek$^{*}$%
\thanks{Yumin Han and Dong-Hee Paek are with the Department of
Mobility Science and Engineering, Korea University, Sejong 30019,
Republic of Korea.}%
\thanks{$^{*}$Corresponding author: Dong-Hee Paek
(\texttt{dhpaek@korea.ac.kr}).}%
}

\begin{document}
\bstctlcite{IEEEexample:BSTcontrol}

\maketitle
\thispagestyle{empty}
\pagestyle{empty}

\begin{abstract}
\input{sections/abstract}
\end{abstract}


\input{sections/1_intro}
\input{sections/2_related}
\input{sections/3_method}
\input{sections/4_protocol}
\input{sections/5_experiments}
\input{sections/6_limitations}
\input{sections/7_conclusion}
\input{sections/8_genai}

\bibliographystyle{IEEEtran}
\bibliography{bstctl,refs}

\end{document}

%% file: numbers.tex
\newcommand{\StatB}{10,000}%
\newcommand{\StatHolmAlpha}{0.05}%
\newcommand{\EVGTasDTMin}{100}%
\newcommand{\SubKTFrames}{140}%
\newcommand{\SubDFrames}{120}%
\newcommand{\SubDSeq}{13}%
\newcommand{\SubRTFiles}{203}%
\newcommand{\SubRTAdvSeq}{12}%
\newcommand{\SubRTPilotNear}{71}%
\newcommand{\SubRTSedanGT}{223}%
\newcommand{\SubRTAdvSedanGT}{118}%
\newcommand{\SubKHCarGT}{267}%
\newcommand{\SubRSSeq}{28}%
\newcommand{\RTHolmM}{6}%
\newcommand{\RTHone}{+22.97}%
\newcommand{\RTHoneCI}{[11.70, 36.37]}%
\newcommand{\RTHoneHolm}{\ensuremath{<}0.001}%
\newcommand{\RTHtwo}{+5.15}%
\newcommand{\RTHtwoCI}{[\ensuremath{-}1.99, 12.13]}%
\newcommand{\RTHtwoHolm}{0.24}%
\newcommand{\RTHthree}{\ensuremath{-}5.24}%
\newcommand{\RTHthreeCI}{[\ensuremath{-}12.11, 1.29]}%
\newcommand{\RTHthreeHolm}{1.00}%
\newcommand{\RTHfour}{+4.27}%
\newcommand{\RTHfourCI}{[\ensuremath{-}1.13, 8.54]}%
\newcommand{\RTHfourHolm}{0.24}%
\newcommand{\RTHsix}{+2.46}%
\newcommand{\RTHsixCI}{[\ensuremath{-}0.19, 5.15]}%
\newcommand{\RTHsixHolm}{0.18}%
\newcommand{\RTFloorOffSedThreeD}{2.83}%
\newcommand{\RTFreeDetOffSedThreeD}{31.04}%
\newcommand{\RTFreeDetOffSedBEV}{51.76}%
\newcommand{\RTJudgeOnlyConfOffSedThreeD}{20.65}%
\newcommand{\RTJudgeOnlyConfOffSedBEV}{42.29}%
\newcommand{\RTOursOffSedThreeD}{25.80}%
\newcommand{\RTOursOffSedBEV}{44.98}%
\newcommand{\RTOursRzeroOffSedThreeD}{23.34}%
\newcommand{\RTAdvOursOffSedThreeD}{29.69}%
\newcommand{\RTAdvOursRzeroOffSedThreeD}{25.43}%
\newcommand{\FMHFone}{+18.86}%
\newcommand{\FMHFoneCI}{[9.85, 29.01]}%
\newcommand{\FMHFoneHolm}{\ensuremath{<}0.001}%
\newcommand{\FMHSone}{+48.08}%
\newcommand{\FMHSoneCI}{[30.21, 63.82]}%
\newcommand{\FMHSoneHolm}{\ensuremath{<}0.001}%
\newcommand{\FMHStwo}{+0.93}%
\newcommand{\FMHStwoCI}{[\ensuremath{-}6.28, 4.85]}%
\newcommand{\FMHStwoHolm}{0.94}%
\newcommand{\FMHStwoTOSTCI}{[\ensuremath{-}5.06, 3.97]}%
\newcommand{\FMHStwoTOSTMargin}{8}%
\newcommand{\FMKHKzero}{23.02}%
\newcommand{\FMKHKthree}{41.89}%
\newcommand{\FMRTCRLKzeroOffSedBEV}{52.54}%
\newcommand{\FMRTCRKzeroOffSedBEV}{4.47}%
\newcommand{\FMRTCLKzeroOffSedBEV}{51.61}%
\newcommand{\FMHolmM}{3}%
\newcommand{\TRFrames}{70}%
\newcommand{\TRDiff}{+4.16}%
\newcommand{\TRDiffCI}{[\ensuremath{-}3.11, 11.97]}%
\newcommand{\OSKTFrames}{3769}%
\newcommand{\OSKTCarGT}{7874}%
\newcommand{\OSKTFiveKzero}{28.49}%
\newcommand{\OSKTFiveKzeroCI}{[20.32, 35.67]}%
\newcommand{\OSKTFiveKzeroThreeD}{8.40}%
\newcommand{\OSKTFiveKzeroBEVFifty}{74.55}%
\newcommand{\OSKTFiveKthree}{37.90}%
\newcommand{\OSKTFiveKthreeCI}{[27.62, 47.09]}%
\newcommand{\OSKTFiveKthreeThreeD}{15.57}%
\newcommand{\OSKTFiveKthreeBEVFifty}{74.86}%
\newcommand{\OSKTSixKzero}{76.95}%
\newcommand{\OSKTSixKzeroCI}{[66.10, 84.72]}%
\newcommand{\OSKTSixKzeroThreeD}{45.90}%
\newcommand{\OSKTSixKzeroBEVFifty}{90.13}%
\newcommand{\OSKTStrictN}{3333}%
\newcommand{\OSKTSixKzeroStrict}{77.12}%
\newcommand{\OSRTFiles}{5097}%
\newcommand{\OSRTSeq}{17}%
\newcommand{\OSRTSedGT}{6385}%
\newcommand{\OSRTBotGT}{1208}%
\newcommand{\OSRTFive}{54.07}%
\newcommand{\OSRTFiveCI}{[38.25, 65.84]}%
\newcommand{\OSRTFiveThreeD}{30.99}%
\newcommand{\OSRTFiveTrue}{60.13}%
\newcommand{\OSRTSix}{67.18}%
\newcommand{\OSRTSixCI}{[62.55, 75.12]}%
\newcommand{\OSRTSixThreeD}{42.91}%
\newcommand{\OSRTSixTrue}{73.39}%
\newcommand{\OSRTSixBot}{26.10}%
\newcommand{\OSKHCarGT}{267}%
\newcommand{\OSKHFiveKzero}{23.02}%
\newcommand{\OSKHFiveKzeroCI}{[15.98, 33.63]}%
\newcommand{\OSKHFiveKthree}{41.89}%
\newcommand{\OSKHFiveKthreeCI}{[33.44, 53.04]}%
\newcommand{\OSKHSixKzero}{77.89}%
\newcommand{\OSKHSixKzeroCI}{[73.58, 84.76]}%
\newcommand{\OSKHSixKthree}{80.66}%
\newcommand{\OSKHSixKthreeCI}{[75.14, 86.50]}%
\newcommand{\OSKHSixKthreeMinusKzero}{+2.76}%
\newcommand{\OSKHSixKthreeMinusKzeroCI}{[\ensuremath{-}0.90, 5.27]}%
\newcommand{\OSRKSedGT}{223}%
\newcommand{\OSRKFiveCR}{4.47}%
\newcommand{\OSRKFiveCRCI}{[1.33, 11.06]}%
\newcommand{\OSRKFiveCL}{51.61}%
\newcommand{\OSRKFiveCLCI}{[36.57, 67.83]}%
\newcommand{\OSRKFiveCRL}{52.54}%
\newcommand{\OSRKFiveCRLCI}{[33.66, 70.09]}%
\newcommand{\OSRKSixCR}{35.62}%
\newcommand{\OSRKSixCRCI}{[24.18, 51.51]}%
\newcommand{\OSRKSixCL}{63.26}%
\newcommand{\OSRKSixCLCI}{[56.83, 72.57]}%
\newcommand{\OSRKSixCRL}{66.74}%
\newcommand{\OSRKSixCRLCI}{[58.93, 76.50]}%
\newcommand{\OSRKSixAddLidar}{+31.13}%
\newcommand{\OSRKSixAddLidarCI}{[16.99, 41.64]}%
\newcommand{\OSRKSixAddRadar}{+3.49}%
\newcommand{\OSRKSixAddRadarCI}{[\ensuremath{-}2.14, 7.45]}%
\newcommand{\OSRKSixTOSTCI}{[\ensuremath{-}1.36, 6.55]}%
\newcommand{\OSSRSedGT}{6385}%
\newcommand{\OSSRLidar}{60.91}%
\newcommand{\OSSRLidarCI}{[51.10, 70.44]}%
\newcommand{\OSSRRadar}{28.14}%
\newcommand{\OSSRRadarCI}{[13.86, 40.30]}%
\newcommand{\OSSRHumanLidar}{56.08}%
\newcommand{\OSSRHumanLidarCI}{[48.86, 69.82]}%
\newcommand{\OSSRHumanRadar}{25.02}%
\newcommand{\OSSRHumanRadarCI}{[14.33, 36.70]}%
\newcommand{\OSSRLidarMinusHuman}{+4.83}%
\newcommand{\OSSRLidarMinusHumanCI}{[\ensuremath{-}5.69, 11.04]}%
\newcommand{\OSSRRadarMinusHuman}{+3.13}%
\newcommand{\OSSRRadarMinusHumanCI}{[\ensuremath{-}4.13, 8.17]}%
\newcommand{\OSVFrames}{1000}%
\newcommand{\OSVGT}{2127}%
\newcommand{\OSVVZMinusCal}{+10.57}%
\newcommand{\OSVVZMinusCalCI}{[5.57, 14.76]}%
\newcommand{\OSVRFiles}{1000}%
\newcommand{\OSVRGT}{1268}%
\newcommand{\OSVRVFMinusPrior}{+5.33}%
\newcommand{\OSVRVFMinusPriorCI}{[\ensuremath{-}1.78, 14.46]}%
\newcommand{\OSVRVFMinusCal}{+8.27}%
\newcommand{\OSVRVFMinusCalCI}{[4.43, 14.46]}%
\newcommand{\OSVRVFMinusCalHolm}{\ensuremath{<}0.001}%
\newcommand{\OSTITenMinusAll}{\ensuremath{-}39.69}%
\newcommand{\OSTITenMinusAllCI}{[\ensuremath{-}53.99, \ensuremath{-}10.46]}%
\newcommand{\OSTTrackMinusAll}{+3.65}%
\newcommand{\OSTTrackMinusAllCI}{[0.89, 5.39]}%
\newcommand{\OSRFrames}{500}%
\newcommand{\OSRRepeatMinusFirst}{\ensuremath{-}0.61}%
\newcommand{\OSRRepeatMinusFirstCI}{[\ensuremath{-}3.37, 0.42]}%
\newcommand{\OSRMirrorMinusFirst}{\ensuremath{-}3.82}%
\newcommand{\OSRMirrorMinusFirstCI}{[\ensuremath{-}7.13, \ensuremath{-}0.63]}%
\newcommand{\OSVAPrior}{45.90}%
\newcommand{\OSVAPriorBEV}{76.95}%
\newcommand{\OSVACal}{50.51}%
\newcommand{\OSVAVZ}{61.58}%
\newcommand{\OSVAVZMinusCal}{+11.08}%
\newcommand{\OSVAVZMinusCalCI}{[7.03, 15.34]}%
\newcommand{\OSPFreeDetSedThreeD}{37.32}%
\newcommand{\OSPFreeDetSedBEV}{69.96}%
\newcommand{\OSPJudgeOnlyConfSedThreeD}{26.39}%
\newcommand{\OSPJudgeOnlyConfSedBEV}{55.26}%
\newcommand{\OSPOursSedThreeD}{43.14}%
\newcommand{\OSPOursSedBEV}{63.93}%
\newcommand{\OSPHthree}{+5.82}%
\newcommand{\OSPHthreeCI}{[\ensuremath{-}1.25, 17.42]}%
\newcommand{\OSGHolmM}{4}%
\newcommand{\OSGKTFrames}{550}%
\newcommand{\OSGKTNearFrames}{213}%
\newcommand{\OSGKTCarGT}{790}%
\newcommand{\OSGRTFiles}{580}%
\newcommand{\OSGRTSedGT}{893}%
\newcommand{\OSGKTFive}{24.16}%
\newcommand{\OSGKTSix}{70.95}%
\newcommand{\OSGKTSixCI}{[58.71, 79.49]}%
\newcommand{\OSGRTFive}{41.86}%
\newcommand{\OSGRTSix}{64.45}%
\newcommand{\OSGRTSixCI}{[52.43, 75.29]}%
\newcommand{\OSGHone}{+46.79}%
\newcommand{\OSGHoneCI}{[36.15, 54.56]}%
\newcommand{\OSGHoneHolm}{\ensuremath{<}0.001}%
\newcommand{\OSGHtwoHolm}{0.034}%
\newcommand{\OSGHthree}{+22.59}%
\newcommand{\OSGHthreeCI}{[14.67, 30.78]}%
\newcommand{\OSGHthreeHolm}{\ensuremath{<}0.001}%
\newcommand{\OSGHfourHolm}{0.021}%
\newcommand{\OSGKTThreshold}{60}%
\newcommand{\OSGRTThreshold}{50}%
\newcommand{\OSQCarGT}{152}%
\newcommand{\OSQPVRMinusDirect}{+12.89}%
\newcommand{\OSQPVRMinusDirectCI}{[0.70, 21.53]}%
\newcommand{\OSSVStudentMinusCalStudentThreeD}{+5.51}%
\newcommand{\OSSVStudentMinusCalStudentThreeDCI}{[2.38, 8.48]}%
\newcommand{\OSLACostKTUSD}{0.082}%
\newcommand{\OSLACostKTSec}{14.44}%
\newcommand{\OSLACostKTSideUSD}{0.069}%
\newcommand{\OSLACostKTSideSec}{7.02}%
\newcommand{\OSSACovVlm}{27.70}%
\newcommand{\OSSACovVlmCI}{[11.59, 47.20]}%
\newcommand{\OSSAPrecVlm}{86.37}%
\newcommand{\OSSAPrecVlmCI}{[80.54, 95.97]}%
\newcommand{\OSCRCamRad}{34.78}%
\newcommand{\OSCRCamRadCI}{[26.45, 49.19]}%
\newcommand{\OSCRCamRadThreeD}{14.81}%
\newcommand{\OSCRCamRadTrue}{35.49}%
\newcommand{\OSCSRadar}{25.20}%
\newcommand{\OSCSRadarCI}{[13.75, 39.19]}%
\newcommand{\OSCSLidar}{41.99}%
\newcommand{\OSCSLidarCI}{[33.02, 53.98]}%
\newcommand{\OSCSRadarMinusHuman}{+0.18}%
\newcommand{\OSCSRadarMinusHumanCI}{[\ensuremath{-}6.70, 7.41]}%
\newcommand{\OSZCFrames}{826}%
\newcommand{\OSZCCarGT}{1915}%
\newcommand{\OSZCHone}{+3.87}%
\newcommand{\OSZCHoneCI}{[0.54, 7.00]}%
\newcommand{\OSZCHonePraw}{0.016}%
\newcommand{\OSZCKzero}{72.74}%
\newcommand{\OSZCRedraw}{76.61}%
\newcommand{\OSSPCarGT}{7874}%
\newcommand{\OSSPTrainFrames}{3712}%
\newcommand{\OSSPHumanLabels}{14,357}%
\newcommand{\OSSPHumanEightHundredN}{800}%
\newcommand{\OSSPHumanHundredN}{100}%
\newcommand{\OSSPVlm}{80.54}%
\newcommand{\OSSPVlmCI}{[72.23, 87.25]}%
\newcommand{\OSSPHuman}{88.23}%
\newcommand{\OSSPHumanCI}{[80.91, 92.50]}%
\newcommand{\OSSPHumanEightHundred}{87.43}%
\newcommand{\OSSPHumanEightHundredCI}{[79.57, 91.75]}%
\newcommand{\OSSPVlmMinusHuman}{\ensuremath{-}7.69}%
\newcommand{\OSSPVlmMinusHumanCI}{[\ensuremath{-}10.67, \ensuremath{-}4.67]}%
\newcommand{\OSSPVlmThreeD}{65.75}%
\newcommand{\OSSPVlmThreeDCI}{[54.11, 73.64]}%
\newcommand{\OSSPHumanThreeD}{79.13}%
\newcommand{\OSSPHumanThreeDCI}{[69.89, 85.93]}%
\newcommand{\OSSPHumanEightHundredThreeD}{75.97}%
\newcommand{\OSSPVlmMinusHumanThreeD}{\ensuremath{-}13.38}%
\newcommand{\OSSPVlmMinusHumanThreeDCI}{[\ensuremath{-}18.42, \ensuremath{-}10.24]}%
\newcommand{\OSPRVlm}{81.81}%
\newcommand{\OSPRVlmCI}{[73.59, 86.97]}%
\newcommand{\OSPRMinusVlm}{+1.27}%
\newcommand{\OSPRMinusVlmCI}{[\ensuremath{-}1.82, 2.50]}%
\newcommand{\OSPRVlmThreeD}{65.67}%
\newcommand{\OSPRVlmThreeDCI}{[53.85, 74.17]}%
\newcommand{\OSPRMinusVlmThreeD}{\ensuremath{-}0.07}%
\newcommand{\OSPRMinusVlmThreeDCI}{[\ensuremath{-}1.52, 1.60]}%
\newcommand{\CFOKTRedraw}{+17.48}%
\newcommand{\CFOKTRedrawCI}{[9.02, 24.52]}%
\newcommand{\CFORTRedraw}{\ensuremath{-}1.63}%
\newcommand{\CFORTRedrawCI}{[\ensuremath{-}9.92, 7.51]}%
\newcommand{\RVKTPairs}{13,151}%
\newcommand{\RVKTUncertain}{3.24}%
\newcommand{\RVKTPriorCentre}{0.071}%
\newcommand{\RVKTPriorHeight}{0.070}%
\newcommand{\RVKTPriorTop}{0.094}%
\newcommand{\RVKTPriorBottom}{0.061}%
\newcommand{\RVKTCalCentre}{0.047}%
\newcommand{\RVKTCalHeight}{0.080}%
\newcommand{\RVKTCalTop}{0.064}%
\newcommand{\RVKTCalBottom}{0.054}%
\newcommand{\RVKTSideCentre}{0.042}%
\newcommand{\RVKTSideHeight}{0.042}%
\newcommand{\RVKTSideTop}{0.051}%
\newcommand{\RVKTSideBottom}{0.041}%
\newcommand{\RVKTPlane}{0.061}%
\newcommand{\RVRTPairs}{971}%
\newcommand{\RVRTUncertain}{21.63}%
\newcommand{\RVRTPriorCentre}{0.190}%
\newcommand{\RVRTPriorHeight}{0.345}%
\newcommand{\RVRTPriorTop}{0.249}%
\newcommand{\RVRTPriorBottom}{0.212}%
\newcommand{\RVRTCalCentre}{0.174}%
\newcommand{\RVRTCalHeight}{0.324}%
\newcommand{\RVRTCalTop}{0.242}%
\newcommand{\RVRTCalBottom}{0.206}%
\newcommand{\RVRTSideCentre}{0.145}%
\newcommand{\RVRTSideHeight}{0.277}%
\newcommand{\RVRTSideTop}{0.209}%
\newcommand{\RVRTSideBottom}{0.174}%
\newcommand{\RVRTPlane}{0.226}%
\newcommand{\RVKTPriorCommonBEV}{76.95}%
\newcommand{\RVKTPriorCommonThreeD}{45.90}%
\newcommand{\RVKTCalCommonBEV}{76.96}%
\newcommand{\RVKTCalCommonThreeD}{49.38}%
\newcommand{\RVKTSideCommonBEV}{76.94}%
\newcommand{\RVKTSideCommonThreeD}{61.59}%
\newcommand{\RVHeadFiveFlip}{17.61}%
\newcommand{\RVHeadSixFlip}{4.90}%
\newcommand{\RVSizeFive}{\ensuremath{-}4.84}%
\newcommand{\RVSizeFiveCI}{[\ensuremath{-}7.37, \ensuremath{-}2.22]}%
\newcommand{\RVSizeSix}{+1.23}%
\newcommand{\RVSizeSixCI}{[\ensuremath{-}5.19, 5.13]}%
\newcommand{\RVLabN}{16,291}%
\newcommand{\RVLabGT}{10,750}%
\newcommand{\RVLabPSeventy}{68.99}%
\newcommand{\RVLabRSeventy}{74.24}%
\newcommand{\RVLabPSeventyFar}{50.03}%
\newcommand{\RVLabRSeventyFar}{53.65}%
\newcommand{\RVLooDrives}{35}%
\newcommand{\RVLooMin}{+3.18}%
\newcommand{\RVLooMax}{+4.33}%
\newcommand{\RVZFarFrames}{317}%
\newcommand{\RVZFarGT}{848}%
\newcommand{\RVZFar}{+4.88}%
\newcommand{\RVZFarCI}{[0.33, 8.50]}%
\newcommand{\RVDiD}{\ensuremath{-}16.10}%
\newcommand{\RVDiDCI}{[\ensuremath{-}27.08, \ensuremath{-}7.57]}%
\newcommand{\RVDevkitN}{11}%
\newcommand{\RVDevkitMax}{0.00}%
\newcommand{\RVIouAlongTrue}{0.64}%
\newcommand{\RVIouAlongOfficial}{0.38}%
\newcommand{\RVIouAcrossTrue}{0.38}%
\newcommand{\RVIouAcrossOfficial}{0.64}%
\newcommand{\RVStageLabFiveScript}{53.20}%
\newcommand{\RVStageLabFiveRoi}{54.07}%
\newcommand{\RVStageLabFiveYaw}{60.13}%
\newcommand{\RVStageLabSixScript}{64.99}%
\newcommand{\RVStageLabSixRoi}{67.18}%
\newcommand{\RVStageLabSixYaw}{73.39}%
\newcommand{\RVStageLidVlmScript}{54.91}%
\newcommand{\RVStageLidVlmRoi}{60.91}%
\newcommand{\RVStageLidVlmYaw}{62.77}%
\newcommand{\RVStageLidHumanScript}{52.53}%
\newcommand{\RVStageLidHumanRoi}{56.08}%
\newcommand{\RVStageLidHumanYaw}{62.84}%
\newcommand{\RVStageRadVlmScript}{27.23}%
\newcommand{\RVStageRadVlmRoi}{28.14}%
\newcommand{\RVStageRadVlmYaw}{32.74}%
\newcommand{\RVStageRadHumanScript}{24.48}%
\newcommand{\RVStageRadHumanRoi}{25.02}%
\newcommand{\RVStageRadHumanYaw}{31.78}%
\newcommand{\TBBaseBEV}{66.66}%
\newcommand{\TBBaseThreeD}{39.54}%
\newcommand{\TBBaseBEVFifty}{81.46}%
\newcommand{\TBBaseCalBEV}{64.51}%
\newcommand{\TBBaseCalThreeD}{45.35}%
\newcommand{\TBBaseCalBEVFifty}{78.26}%
\newcommand{\TBDDCalBEV}{74.54}%
\newcommand{\TBDDCalThreeD}{50.51}%
\newcommand{\TBDDCalBEVFifty}{87.25}%
\newcommand{\TBDDSideBEV}{76.84}%
\newcommand{\TBDDSideThreeD}{61.58}%
\newcommand{\TBDDSideBEVFifty}{92.03}%
\newcommand{\TBMinusBEV}{+10.30}%
\newcommand{\TBMinusBEVCI}{[3.70, 14.43]}%
\newcommand{\TBMinusBEVPraw}{0.0045}%
\newcommand{\TBMinusFiveBEV}{\ensuremath{-}38.17}%
\newcommand{\TBMinusFiveBEVCI}{[\ensuremath{-}44.64, \ensuremath{-}33.47]}%
\newcommand{\TBMinusCalThreeD}{+5.16}%
\newcommand{\TBMinusCalThreeDCI}{[\ensuremath{-}0.28, 9.30]}%
\newcommand{\TBDevFrames}{500}%
\newcommand{\TBMaskSec}{0.27}%
\newcommand{\TBEmptyFrames}{86}%
\newcommand{\TBBaseBEVBootCI}{[57.85, 74.63]}%
\newcommand{\HBHumanBEV}{82.09}%
\newcommand{\HBHumanBEVCI}{[74.91, 86.67]}%
\newcommand{\HBVlmBEV}{81.61}%
\newcommand{\HBVlmBEVCI}{[71.96, 87.77]}%
\newcommand{\HBSelfBEV}{85.90}%
\newcommand{\HBSelfBEVCI}{[79.90, 90.41]}%
\newcommand{\HBVlmMinusHumanBEV}{\ensuremath{-}0.48}%
\newcommand{\HBVlmMinusHumanBEVCI}{[\ensuremath{-}4.62, 3.10]}%
\newcommand{\HBVlmMinusHumanBEVPraw}{0.89}%
\newcommand{\HBVlmMinusSelfBEV}{\ensuremath{-}4.29}%
\newcommand{\HBVlmMinusSelfBEVCI}{[\ensuremath{-}9.70, \ensuremath{-}0.74]}%
\newcommand{\HBVlmMinusSelfBEVHolm}{0.026}%
\newcommand{\HBCalBEV}{77.57}%
\newcommand{\HBHumanThreeD}{67.70}%
\newcommand{\HBHumanThreeDCI}{[56.86, 75.02]}%
\newcommand{\HBVlmThreeD}{66.40}%
\newcommand{\HBVlmThreeDCI}{[54.51, 74.82]}%
\newcommand{\HBSelfThreeD}{73.00}%
\newcommand{\HBSelfThreeDCI}{[63.01, 79.96]}%
\newcommand{\HBVlmMinusHumanThreeD}{\ensuremath{-}1.30}%
\newcommand{\HBVlmMinusHumanThreeDCI}{[\ensuremath{-}5.26, 2.50]}%
\newcommand{\HBVlmMinusSelfThreeD}{\ensuremath{-}6.60}%
\newcommand{\HBVlmMinusSelfThreeDCI}{[\ensuremath{-}11.34, \ensuremath{-}2.69]}%
\newcommand{\HBVlmMinusSelfThreeDHolm}{0.0057}%
\newcommand{\HBSelfMinusHumanThreeD}{+5.30}%
\newcommand{\HBSelfMinusHumanThreeDCI}{[4.43, 6.67]}%
\newcommand{\HBCalThreeD}{57.23}%
\newcommand{\HBSideMinusCalThreeD}{+8.52}%
\newcommand{\HBSideMinusCalThreeDCI}{[5.54, 11.93]}%
\newcommand{\SRCtrFiveMatch}{73.47}%
\newcommand{\SRCtrFiveLonMed}{0.26}%
\newcommand{\SRCtrFiveLatMed}{0.11}%
\newcommand{\SRCtrSixMatch}{91.42}%
\newcommand{\SRCtrSixLonMed}{0.15}%
\newcommand{\SRCtrSixLonNinety}{0.39}%
\newcommand{\SRCtrSixLatMed}{0.06}%
\newcommand{\SRCtrSixLatNinety}{0.18}%
\newcommand{\SRCtrSixMatchNear}{94.41}%
\newcommand{\SRCtrSixLonMedNear}{0.11}%
\newcommand{\SRCtrSixLatMedNear}{0.05}%
\newcommand{\SRCtrSixMatchFar}{82.46}%
\newcommand{\SRCtrSixLonMedFar}{0.22}%
\newcommand{\SRCtrSixLatMedFar}{0.09}%
\newcommand{\SRCtrGT}{14,385}%
\newcommand{\SRSwapPriorCentre}{60.81}%
\newcommand{\SRSwapPriorHeading}{46.40}%
\newcommand{\SRSwapPriorSize}{52.80}%
\newcommand{\SRSwapPriorVertical}{78.48}%
\newcommand{\SRSwapCalCentre}{63.30}%
\newcommand{\SRSwapCalHeading}{50.63}%
\newcommand{\SRSwapCalSize}{55.36}%
\newcommand{\SRSwapCalVertical}{78.48}%
\newcommand{\SRSwapSideCentre}{78.90}%
\newcommand{\SRSwapSideHeading}{62.17}%
\newcommand{\SRSwapSideSize}{66.57}%
\newcommand{\SRSwapSideVertical}{78.49}%
\newcommand{\SRRestFrames}{3612}%
\newcommand{\SRIters}{24,000}%
\newcommand{\SRLabTP}{7981}%
\newcommand{\SRLabFP}{3587}%
\newcommand{\SRLabIgnored}{4723}%
\newcommand{\SRHundredDiff}{0.18}%
\newcommand{\SRCalFrames}{400}%
\newcommand{\SRDrawVlmMinusHumanThreeDMin}{\ensuremath{-}1.80}%
\newcommand{\SRDrawVlmMinusHumanThreeDMax}{\ensuremath{-}0.95}%
\newcommand{\SRDrawSelfMinusHumanThreeDMin}{+3.93}%
\newcommand{\SRDrawSelfMinusHumanThreeDMax}{+6.39}%
\newcommand{\SRSeedVlmThreeDMin}{64.47}%
\newcommand{\SRSeedVlmThreeDMax}{65.75}%
\newcommand{\SRSeedHumanThreeDMin}{78.61}%
\newcommand{\SRSeedHumanThreeDMax}{79.56}%
\newcommand{\SRKGFarFrames}{337}%
\newcommand{\SRKGFarGT}{273}%
\newcommand{\SRKGFar}{+45.01}%
\newcommand{\SRKGFarCI}{[31.10, 54.23]}%
\newcommand{\SRPlaneShift}{0.027}%
\newcommand{\SRTrueFiveAddLidar}{+53.45}%
\newcommand{\SRTrueFiveAddLidarCI}{[36.50, 68.73]}%
\newcommand{\SRTrueFiveAddRadar}{+0.24}%
\newcommand{\SRTrueFiveAddRadarCI}{[\ensuremath{-}4.56, 5.17]}%
\newcommand{\SRTrueSixAddLidar}{+43.67}%
\newcommand{\SRTrueSixAddLidarCI}{[34.92, 53.47]}%
\newcommand{\SRTrueSixAddRadar}{+4.65}%
\newcommand{\SRTrueSixAddRadarCI}{[0.82, 8.64]}%
\newcommand{\SRTrueSixAddRadarPraw}{0.027}%
\newcommand{\SRTrueDetLidar}{\ensuremath{-}0.07}%
\newcommand{\SRTrueDetLidarCI}{[\ensuremath{-}8.86, 6.37]}%
\newcommand{\SRTrueDetRadar}{+0.96}%
\newcommand{\SRTrueDetRadarCI}{[\ensuremath{-}6.10, 4.61]}%
\newcommand{\SRTrueGap}{+26.59}%
\newcommand{\SRTrueGapCI}{[16.98, 35.53]}%
\newcommand{\SROneSidedKT}{61.58}%
\newcommand{\SROneSidedRT}{54.38}%
\newcommand{\SRPriorFiles}{8132}%
\newcommand{\SRListRTN}{203}%
\newcommand{\SRListRTSeq}{17}%
\newcommand{\SRListRGN}{580}%
\newcommand{\SRListRGSeq}{28}%
\newcommand{\SRListRGPriorSeq}{28}%
\newcommand{\SRListRGPriorFiles}{0}%
\newcommand{\SRListFullN}{5097}%
\newcommand{\SRListFullSeq}{17}%
\newcommand{\SRListFullPriorSeq}{0}%
\newcommand{\SRListSideN}{1000}%
\newcommand{\SRListSideSeq}{17}%
\newcommand{\SRListKHN}{140}%
\newcommand{\SRListKHDrives}{22}%
\newcommand{\SRListKGN}{550}%
\newcommand{\SRListKGDrives}{73}%
\newcommand{\SRListKZN}{826}%
\newcommand{\SRListKZDrives}{35}%
\newcommand{\SRListValN}{3769}%
\newcommand{\SRListValDrives}{45}%
\newcommand{\SRListKSideN}{1000}%
\newcommand{\SRListKSideDrives}{36}%
\newcommand{\SRListKZSharedKH}{22}%
\newcommand{\SRListKZSharedKG}{13}%
\newcommand{\SBSideThreeD}{53.37}%
\newcommand{\SBDDMinusBaseThreeD}{+8.21}%
\newcommand{\SBDDMinusBaseThreeDCI}{[2.49, 12.18]}%
\newcommand{\SBDDMinusBaseThreeDPraw}{0.0070}%
\newcommand{\SBSideMinusCalThreeD}{+8.02}%
\newcommand{\SBSideMinusCalThreeDCI}{[4.03, 13.26]}%
\newcommand{\SBSideBEV}{66.74}%
\newcommand{\SBSideMinusCalHolm}{\ensuremath{<}0.001}%
\newcommand{\OFMidBEV}{79.50}%
\newcommand{\OFMidFlip}{5.40}%
\newcommand{\OFMidCentre}{0.180}%
\newcommand{\OFDirBEV}{77.38}%
\newcommand{\OFDirFlip}{5.19}%
\newcommand{\OFDirCentre}{0.188}%
\newcommand{\OFDiffBEV}{+2.11}%
\newcommand{\OFDiffBEVCI}{[\ensuremath{-}0.30, 2.73]}%
\newcommand{\OFFrames}{1000}%
\newcommand{\OFGT}{2127}%
\newcommand{\BSBaseBEV}{78.59}%
\newcommand{\BSDiffBEV}{\ensuremath{-}1.02}%
\newcommand{\BSDiffBEVCI}{[\ensuremath{-}5.59, 2.75]}%
\newcommand{\BSBaseThreeD}{58.67}%

%% file: sections/abstract.tex
Which improvements in automatic 3D car annotations carry over to detector training? DirectDraw asks a general-purpose vision-language model for oriented footprints in single-frame sensor views, without object proposals. It initializes vertical geometry from training-set statistics and refines it using object-centered views.
In exploratory KITTI experiments at 0.7 IoU, replacing calibrated LiDAR heights with side-view estimates raised label 3D AP from \OSVACal{} to \OSVAVZ{} and the 3D AP of a SECOND detector trained on such labels from \HBCalThreeD{} to \OSSPVlmThreeD{}.
Zoomed redrawing improved label bird's-eye-view (BEV) AP in a pre-specified test, but we detected no gain in the detector.
With \OSSPHumanHundredN{} manually labeled frames, self-training reached \HBSelfThreeD{} 3D AP, against \HBHumanThreeD{} for manual labels alone and \HBVlmThreeD{} when adding DirectDraw labels.
In further pre-specified tests, claude-opus-5-6 exceeded claude-opus-5-5 by \OSGHone{} BEV AP points on KITTI and \OSGHthree{} on K-Radar.
Vertical geometry is thus a correctable source of error on KITTI, and annotations should also be judged by the detectors trained on them.

%% file: sections/1_intro.tex
\section{Introduction}\label{sec:intro}

Automated vehicles and mobile robots carry cameras, LiDAR and increasingly 4D radar, and every new sensor suite needs 3D box labels, which are slow to draw by hand.
Radar returns are especially hard to annotate directly, so 4D-radar datasets record LiDAR and cameras as references~\cite{kradar,vod}, from which radar labels are usually transferred~\cite{sun2024autolabel}.
Recent auto-labelers use foundation models for semantics, object size, segmentation or verification, and leave position and heading to geometry fitting or a trained 3D head~\cite{openannotate3d,openbox,vespa,slf,chen2026vlmdims}.

We ask which corrections of automatically drawn 3D car labels also improve a detector that is trained on them.
To study this, we let a general-purpose vision-language model (VLM) take over the geometric step itself.
In \emph{DirectDraw} (Fig.~\ref{fig:overview}), a VLM without task-specific training sees rendered sensor panels of one frame and returns, for every car, the front and rear edge midpoints and the width of its bird's-eye-view (BEV) footprint, without object proposals or per-object prompts.
Two further calls correct this first drawing: \emph{side-view heights} read the top and bottom of each box from object-centered sections, and a \emph{zoomed redraw} draws the footprints again in enlarged windows.
On KITTI~\cite{kitti}, the first correction raised the accuracy of the labels and of the detector; the second raised that of the labels, but we detected no gain in the detector.

Such results are easy to overstate: test sets are small and clustered by drive, prompts can be tuned while outcomes are visible, and vendor models are replaced within months.
We therefore resample whole drives, send identical requests to two consecutive versions of one vendor's model, and separate \emph{internally pre-specified} tests, whose hypotheses and frame lists we fixed in a tagged commit before the model calls under test, from exploratory results on frames whose labels had been opened before. The tags are in our own repository, without an external timestamp.
Results concern KITTI Car and K-Radar~\cite{kradar} Sedan.

Our contributions are:
\begin{enumerate}
\item We introduce DirectDraw, which predicts oriented car footprints from single-frame sensor views by asking a general-purpose VLM for the front and rear edge midpoints and the width of each car, without external object proposals.
\item We refine the vertical position and height of each box from object-centered views, apply the same step to an automatic 2D-prompt baseline, and compare it with a zoomed redraw of the footprint.
\item We evaluate the annotations on KITTI and K-Radar and measure how each correction affects detector training on KITTI: side-view refinement improves SECOND by \HBSideMinusCalThreeD{} points in 3D AP over calibrated LiDAR heights, while neither the zoomed redraw nor the lead in footprint accuracy over the 2D-prompt baseline yields a detectable gain.
\end{enumerate}

%% file: sections/2_related.tex
\section{Related Work}\label{sec:related}

\textbf{Foundation models for 3D labels.}
SAM3D~\cite{sam3d} segments a LiDAR BEV image, fits a rectangle to each mask and takes the height from the enclosed points; SLF~\cite{slf} turns 2D prompts into image masks, fits a 3D shape to them and trains detectors on the result.
OpenBox~\cite{openbox} associates 2D instance cues with 3D points and VESPA~\cite{vespa} adds language-model size priors to point clusters, partly over several scans; Chen et al.~\cite{chen2026vlmdims} let a VLM recognize make, model and generation from vehicle crops and return the dimensions of that vehicle; and VLMs also validate pseudo-labels~\cite{ma2026vlmval}.
In DirectDraw the VLM itself outputs the footprint of every car in a scene, from one frame and without per-object prompts.
Offboard labelers reach human-like quality but are trained on large labeled sets~\cite{qi2021offboard}.

\textbf{3D boxes from VLMs.}
Multimodal models that emit 3D boxes are usually trained for it~\cite{cubellm}; Qwen3-VL~\cite{qwen3vl} returns 3D boxes for a category named in the prompt of one camera image and is scored by mAP at IoU 0.15 on Omni3D.
BOP-Refer~\cite{boprefer} scores 3D boxes that untrained frontier VLMs give for one referred object in a single image, and grounding agents work indoors under loose IoU thresholds~\cite{vlmgrounder}; an early test of LiDAR BEV images was qualitative~\cite{gpt4v_ad}.
Question-answering benchmarks report weak depth and distance estimates~\cite{blink,qspatial}.
We evaluate all cars of a road scene at strict IoU, from several sensors, and follow the labels into detector training.

%% file: sections/3_method.tex
\section{Method}\label{sec:method}

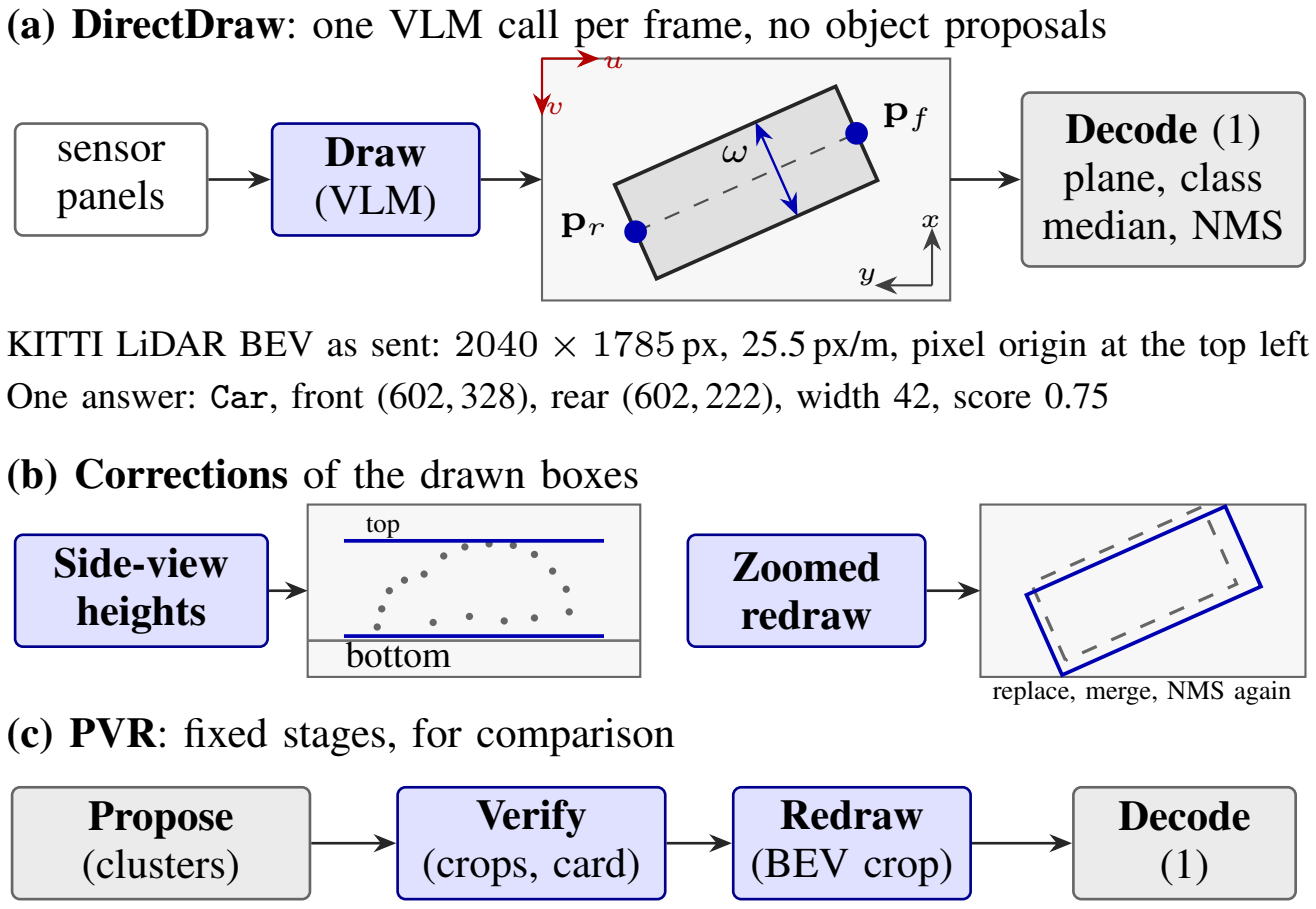
\begin{figure}[t]
\centering
\input{figs/fig_overview_ral.tex}
\caption{(a)~DirectDraw: from rendered panels, the VLM returns for each car the midpoints $\mathbf{p}_f,\mathbf{p}_r$ of the front and rear edges and the width $\omega$ in BEV pixels; a fixed decoder makes the box. \emph{Proposal-free} and \emph{zero-shot} refer to this first, scene-level drawing. (b)~Corrections: the VLM reads top and bottom in object-centered sections, or draws the footprints again in enlarged windows. (c)~PVR, the multi-step comparison pipeline. Blue: VLM call; grey: no model call. Schematic, drawn with Claude Code.}
\label{fig:overview}
\end{figure}

\textbf{Use of human labels.}\label{sec:method-setting}
Labels of a target frame never enter the request that draws it: labelers run under an audit hook that refuses label paths, predictions are sealed with SHA-256 manifests, and a separate evaluator reads the ground truth (GT) afterwards.
The labelers are untrained but not label-free; human labels enter at three places.
(i)~\emph{Label generation} uses class medians of the box height, on K-Radar also of the center height; the medians also give the reference extent that the side-view request shows. On KITTI they come from all \OSSPHumanLabels{} cars of the train split, except that studies (ii) and (iii) of Table~\ref{tab:confirmatory} use drives other than the scored ones; on K-Radar they come from \SRPriorFiles{} train files. Replacing only the decoder's height median by that of \OSSPHumanHundredN{} train frames, with the stored VLM answers, changes KITTI 3D AP by at most \SRHundredDiff{} points (three draws). Solved examples appear only where stated: three train scenes in \emph{3-shot} requests and four train objects in the K-Radar side-view requests.
(ii)~\emph{Calibration and settings}: the calibrated LiDAR rule below was fitted on \SRCalFrames{} train frames per dataset, and prompts and settings were chosen on development frames, which on KITTI belong to the val split (Sec.~\ref{sec:protocol}).
(iii)~\emph{Detector training} uses manual boxes only where stated; the anchors of the K-Radar detectors have the size and bottom height of the train medians.
The ground plane needs no label on KITTI, where we read the per-frame road planes distributed with AVOD~\cite{avod}; on K-Radar it is one plane fitted to the train sequences for DirectDraw, and a plane fitted to the LiDAR points of each frame for PVR.

\textbf{DirectDraw.}\label{sec:method-direct}
One request shows one image per sensor and states the pixel origin and the driving direction (Fig.~\ref{fig:overview}a). The LiDAR BEV (25.5\,px/m) covers $x\in[0,70]$, $y\in[-40,40]$\,m on KITTI and $x\in[0,77]$, $y\in[-18.5,18]$\,m on K-Radar and colors the height above the plane; the radar BEV on the same grid shows the maximum log power per cell, without Doppler; the camera image is the forward view.
KITTI uses camera and LiDAR (Cam+LiDAR); on K-Radar we compare Cam+Radar, Cam+LiDAR and Cam+LiDAR+Radar.
The VLM returns up to 64 detections, each a class, a score, the edge midpoints $\mathbf{p}_f,\mathbf{p}_r$ and the width $\omega$. With the inverse grid map $\pi^{-1}$ and scale $\rho$\,px/m,
\begin{equation}
\begin{gathered}
\mathbf{f}=\pi^{-1}(\mathbf{p}_f),\;\;\mathbf{r}=\pi^{-1}(\mathbf{p}_r),\;\;
(x,y)=\tfrac{1}{2}(\mathbf{f}+\mathbf{r}),\\
l=\lVert\mathbf{f}-\mathbf{r}\rVert,\;\;
w=\omega/\rho,\;\;
\theta=\operatorname{atan2}(f_y-r_y,\,f_x-r_x),\\
z=g(x,y)+\Delta z_c,\qquad h=h_c,
\end{gathered}
\label{eq:decode}
\end{equation}
where $g$ is the ground plane, $h_c$ the train median height of class $c$, and $\Delta z_c$ is $h_c/2$ on KITTI and the train median center offset on K-Radar; class-wise rotated BEV non-maximum suppression (NMS, IoU 0.5) follows.
The VLM thus decides class and footprint, and the last line, the \emph{prior heights}, is a fixed rule.

\textbf{Side-view heights.}\label{sec:method-vertical}
Footprint, class and score of a drawn box stay fixed. For each box we render a side and a front section of the LiDAR points within 0.3\,m of the box (80\,px/m, $-2$ to 5\,m above the plane) and a camera crop, and the VLM returns the image rows of the object's top and bottom, all boxes of a frame in one call. The request also shows the extent given by the class median as a reference and asks for the answer \emph{uncertain} if the evidence does not allow a better one. The prior heights are kept if the answer is uncertain or missing, or if the height is below half or above twice the class median.
Without a VLM, the \emph{calibrated LiDAR rule} takes the 99th percentile of the point heights in the footprint as the top and the plane as the bottom, each shifted by its median offset in the train labels; with fewer than 20 points the top falls back to the train median.

\textbf{Zoomed redraw.}
For the four highest-scored boxes of a frame, the raw points are rendered again at 51\,px/m in a window of $\pm1.5\max(l,w)$ (6 to 15\,m) around the box, and the VLM draws all boxes in the window. Old boxes that lie completely inside a window are dropped; the class-wise NMS of the first drawing then runs again on the kept and the new boxes, with kept boxes ahead of new ones.

\textbf{Propose--Verify--Redraw (PVR).}\label{sec:method-agentic}
As a multi-step alternative on K-Radar, LiDAR points 0.25--2.20\,m above the plane are clustered (\emph{Propose}, no VLM; up to 64 class-median boxes). The VLM accepts candidates with a confidence above 0.35 from a numbered BEV~\cite{som}, image crops and an \emph{evidence card} with LiDAR and radar point counts, radar power and Doppler (\emph{Verify}), and draws each accepted box again in a crop (\emph{Redraw}).
\emph{Geometry-only} emits every candidate, \emph{Verify-only} omits the redraw, \emph{PVR (radar masked)} hides the radar values, and \emph{DirectDraw (pipeline panels)} draws on PVR's own images.

\textbf{2D-prompt baseline.}\label{sec:method-baseline}
As an automatic labeler with the same input on KITTI, we follow the segment--lift--fit recipe of SLF~\cite{slf} in our own implementation, not a reproduction: Faster R-CNN trained on COCO proposes car boxes, SAM~\cite{sam} segments them, and a class-median box is fitted to the largest LiDAR cluster inside each mask by point-to-face distance and 2D-box overlap, with the visible faces fixed. Its settings were selected on \TBDevFrames{} human-labeled train frames. The side-view step is applied to its boxes with the same renderer, model, prompt and fallback rules.

\textbf{Detectors.}\label{sec:method-students}
We train the standard MMDetection3D~\cite{mmdet3d} car configurations of SECOND~\cite{second} on LiDAR and PointPillars~\cite{pointpillars} on sparse 4D-radar points with a fixed schedule and no validation-based selection, on drawn boxes with a score of at least 0.30.
The database of the GT-sampling augmentation is built for each run from the labels that this run may use, so manual boxes enter it only for frames counted as human-labeled.
Under the \emph{standard protocol} the KITTI train split (\OSSPTrainFrames{} frames) is labeled and the detector is evaluated on val.
In \emph{cross-labeling}, a detector trained on one half of the drives (KITTI val) or sequences (K-Radar) predicts the other half, and both halves are scored together.

%% file: figs/fig_overview_ral.tex
\begin{tikzpicture}[x=1mm, y=1mm,
  font=\footnotesize,
  >={Stealth[length=1.5mm, width=1.2mm]},
  stage/.style={draw, rounded corners=1.5pt, align=center, inner sep=1.0pt,
                line width=0.5pt, minimum height=7.4mm},
  vlm/.style={stage, fill=blue!12, draw=blue!55!black},
  geo/.style={stage, fill=black!8, draw=black!60},
  io/.style={stage, fill=white, draw=black!60},
  flow/.style={->, line width=0.5pt, draw=black!85},
  lab/.style={font=\scriptsize, inner sep=0.6pt},
]
\node[anchor=west, inner sep=0pt] at (0,61.5) {\textbf{(a) DirectDraw}: one VLM call per frame, no object proposals};
\begin{scope}[yshift=8mm]
\node[io,  text width=12mm] (pan) at (7,43.5) {sensor\\panels};
\node[vlm, text width=13mm] (draw) at (24.5,43.5) {\textbf{Draw}\\(VLM)};
\draw[flow] (pan) -- (draw);
\draw[black!60, line width=0.4pt, fill=black!3] (35.5,35.5) rectangle (62.5,51.5);
\begin{scope}[shift={(49,43.3)}, rotate=24]
  \draw[line width=0.7pt, draw=black!85, fill=black!12] (-8,-3.4) rectangle (8,3.4);
  \draw[line width=0.4pt, dashed, draw=black!70] (-8,0) -- (8,0);
  \fill[blue!70!black] (8,0) circle (0.75) (-8,0) circle (0.75);
  \draw[<->, line width=0.45pt, draw=blue!70!black] (2.2,-3.4) -- (2.2,3.4);
\end{scope}
\node[lab] at (59.7,47.6) {$\mathbf{p}_f$};
\node[lab] at (38.3,40.5) {$\mathbf{p}_r$};
\node[lab] at (48.3,45.2) {$\omega$};
\draw[flow] (draw.east) -- (35.5,43.5);
\node[geo, text width=18mm, minimum height=11.5mm] (dec) at (76.6,43.5) {\textbf{Decode} \eqref{eq:decode}\\plane, class\\median, NMS};
\draw[flow] (62.5,43.5) -- (dec.west);
\draw[->, line width=0.4pt, draw=red!70!black] (35.5,51.5) -- (39.3,51.5);
\draw[->, line width=0.4pt, draw=red!70!black] (35.5,51.5) -- (35.5,47.7);
\node[lab, anchor=north west, text=red!70!black] at (39.2,51.9) {\tiny $u$};
\node[lab, anchor=north west, text=red!70!black] at (35.4,48.9) {\tiny $v$};
\draw[->, line width=0.4pt, draw=black!75] (61.3,36.5) -- (61.3,40.3);
\draw[->, line width=0.4pt, draw=black!75] (61.3,36.5) -- (57.5,36.5);
\node[lab, anchor=south] at (61.2,40.1) {\tiny $x$};
\node[lab, anchor=south] at (57.0,36.2) {\tiny $y$};
\end{scope}
\node[anchor=west, inner sep=0pt, font=\scriptsize] at (0,40.4) {KITTI LiDAR BEV as sent: $2040\times1785$\,px, 25.5\,px/m, pixel origin at the top left};
\node[anchor=west, inner sep=0pt, font=\scriptsize] at (0,37.0) {One answer: \texttt{Car}, front (602,\,328), rear (602,\,222), width 42, score 0.75};
\node[anchor=west, inner sep=0pt] at (0,31.8) {\textbf{(b) Corrections} of the drawn boxes};
\node[vlm, text width=16mm] (sv) at (9,24.3) {\textbf{Side-view}\\\textbf{heights}};
\draw[black!60, line width=0.4pt, fill=black!3] (20,18.6) rectangle (42,30);
\draw[black!55, line width=0.5pt] (20,21) -- (42,21);
\foreach \px/\py in {24.6/21.9,24.9/23.1,25.4/24.3,26.4/25.0,27.7/25.4,29.0/26.6,30.4/27.2,32.0/27.4,33.6/27.3,35.0/26.7,36.2/25.6,37.1/24.4,37.3/22.9,28.3/22.2,30.7/22.6,33.0/22.3,35.0/22.5}
  \fill[black!60] (\px,\py) circle (0.24);
\draw[blue!70!black, line width=0.7pt] (22.4,27.6) -- (39.6,27.6) (22.4,21.3) -- (39.6,21.3);
\node[lab, anchor=south] at (25.0,27.5) {\tiny top};
\node[lab, anchor=north] at (26.0,21.2) {bottom};
\draw[flow] (sv.east) -- (20,24.3);
\node[vlm, text width=15mm] (zr) at (53,24.3) {\textbf{Zoomed}\\\textbf{redraw}};
\draw[black!60, line width=0.4pt, fill=black!3] (64.5,18.6) rectangle (86,30);
\begin{scope}[shift={(75.3,24.3)}, rotate=24]
  \draw[line width=0.6pt, dashed, draw=black!60] (-6.6,-2.1) rectangle (5.8,3.5);
  \draw[line width=0.7pt, draw=blue!70!black] (-7.2,-2.9) rectangle (7.2,2.9);
\end{scope}
\draw[flow] (zr.east) -- (64.5,24.3);
\node[lab, anchor=north] at (75.2,18.6) {\tiny replace, merge, NMS again};
\node[anchor=west, inner sep=0pt] at (0,14.6) {\textbf{(c) PVR}: fixed stages, for comparison};
\node[geo, text width=19mm] (prop) at (10.3,7.6) {\textbf{Propose}\\(clusters)};
\node[vlm, text width=17mm] (ver) at (34.8,7.6) {\textbf{Verify}\\(crops, card)};
\node[vlm, text width=15mm] (red) at (56,7.6) {\textbf{Redraw}\\(BEV crop)};
\node[geo, text width=14mm] (dec2) at (78,7.6) {\textbf{Decode}\\\eqref{eq:decode}};
\draw[flow] (prop) -- (ver);
\draw[flow] (ver) -- (red);
\draw[flow] (red) -- (dec2);
\end{tikzpicture}%

%% file: sections/4_protocol.tex
\section{Evaluation Protocol}\label{sec:protocol}

\input{tables/tab_confirmatory}

\input{tables/tab_lists}

\textbf{Data.}
Table~\ref{tab:lists} gives all lists on which we report tests or full-scale results. On KITTI~\cite{kitti} the main list is the val split. Prompts and settings had been chosen with claude-opus-5-5 on up to \SubKTFrames{} frames of this split, so val results are not independent of development (on the \OSKTStrictN{} val frames away from all frames used before, claude-opus-5-6 has \OSKTSixKzeroStrict{} BEV AP, against \OSKTSixKzero{} on all); the side-view subset and the lists of studies (ii) to (iv) contain none of these frames.
On K-Radar~\cite{kradar} (labels v2.0), sequences are divided into three disjoint pools: \SubRSSeq{} for priors, plane and examples, \SubDSeq{} for development (\SubDFrames{} files) and \OSRTSeq{} for testing. The \emph{full list} is every official test file of the \OSRTSeq{} test sequences, and \emph{K-Radar-test} a subset of it. The K-Radar list of study (iii) is separate from both: it takes official \emph{test} files of the \SRListRGSeq{} prior sequences, whose \emph{train} files gave the priors, so it shares scenes, but no file, with them.
Lists were built without opening GT and frozen by hash; compared arms share list and evaluator.

\textbf{Metrics.}
KITTI uses AP$_{\mathrm{R40}}$~\cite{monodis} at moderate difficulty and IoU 0.7. BEV AP scores what the VLM draws, 3D AP adds the heights.
K-Radar uses the benchmark's 41-point Sedan AP at IoU 0.5 in its region of interest ($x\in[0,72]$, $|y|\le16$\,m).
On the claude-opus-5-6 results, the official KITTI devkit, rebuilt from source, agreed with our evaluator on all \RVDevkitN{} prediction sets tested (largest difference \RVDevkitMax{}\,pp).

\textbf{K-Radar evaluator.}
As a public issue reports,\footnote{\url{https://github.com/kaist-avelab/K-Radar/issues/81}} the official script swaps the BEV axes without converting the yaw, which rotates every box by $90^\circ$ about its center: a $4.6\times2.2$\,m box shifted by 1\,m along its heading scores IoU \RVIouAlongOfficial{} instead of \RVIouAlongTrue{}, and across it \RVIouAcrossOfficial{} instead of \RVIouAcrossTrue{}. GT scored as predictions still reaches \EVGTasDTMin{}, so this check cannot reveal it.
We distinguish the \emph{official script}, i.e., the rules of the public code in our port, checked against that code; \emph{official geometry}, our own float64 port that keeps the yaw defect but also applies the GT region filter to predictions, fixed as primary before the tests; and \emph{true geometry}, the same port with corrected yaw. Table~\ref{tab:stages} scores the same predictions at all three, and we repeat the version, sensor and detector contrasts in true geometry.

\textbf{Statistics.}
Intervals are 95\% $t$-adjusted intervals of a paired cluster bootstrap~\cite{efron1979,field2007cluster} over drives or sequences ($B{=}$\StatB{}); $p$-values invert the same bounds, and Holm's procedure~\cite{holm1979} controls each family at \StatHolmAlpha{}. They reflect the sampling of drives, not repeated generation or training. Differences are computed from unrounded values.
A non-rejection or a similar point estimate is not equivalence, which needs two one-sided tests (TOST).

\textbf{Pre-specified tests and exclusions.}
Table~\ref{tab:confirmatory} lists all tests of the four studies that we fixed in tagged commits (hypotheses, metric, list hash, analysis script) before the model calls under test~\cite{nosek2018prereg}; we call only these \emph{pre-specified}. In (iv) the zero-shot boxes already existed and only the redraw calls followed the tag.
Studies (i) and (ii) use claude-opus-5-5 on the held-out subsets. Two members of (i) are not shown: a replica with another vendor's model, which stays in the family as a failed measurement, and H5, a heading verifier that the frozen PVR does not have and that a rule fixed beforehand removed.
Studies (iii) and (iv) use frames that we had never scored; the thresholds of (iii) and the hypothesis of (iv) were chosen knowing exploratory results on other frames.
Some frames are neighbors of frames used earlier. On KITTI we call a frame \emph{near} if the raw recording index differs by less than 5 from a used frame of the same drive: \OSGKTNearFrames{} of the \OSGKTFrames{} frames in (iii), mostly near the height calibration, and more than half in (iv); both contrasts are repeated below without them. In (i) and (ii), \SubRTPilotNear{} of the \SubRTFiles{} K-Radar-test files lie within ten files of a pilot.
Everything else is \emph{exploratory}: the labels had been opened before, although the claude-opus-5-6 contrasts were written down before generation.
Both models run at reasoning effort medium; the served model id is checked per call.

%% file: tables/tab_confirmatory.tex
\begin{table*}[t]
\caption{Internally pre-specified tests}
\label{tab:confirmatory}
\centering\footnotesize\setlength{\tabcolsep}{4pt}
\begin{tabular}{@{}llccc@{}}
\toprule
ID & Contrast (first arm $-$ second arm) & AP of the two arms & $\Delta$ [95\% CI] & Holm $p$ \\
\midrule
\multicolumn{5}{@{}l}{\textit{(i) Structure}: K-Radar-test, claude-opus-5-5, Sedan 3D AP@0.5, \SubRTSedanGT{} GT; one-sided, $m{=}\RTHolmM{}$} \\
H1 & PVR $-$ Geometry-only & \RTOursOffSedThreeD{} / \RTFloorOffSedThreeD{} & \RTHone{} \RTHoneCI{} & \RTHoneHolm{}$^\dagger$ \\
H2 & PVR $-$ Verify-only (the redraw step) & \RTOursOffSedThreeD{} / \RTJudgeOnlyConfOffSedThreeD{} & \RTHtwo{} \RTHtwoCI{} & \RTHtwoHolm{} \\
H3 & PVR $-$ DirectDraw (pipeline panels) & \RTOursOffSedThreeD{} / \RTFreeDetOffSedThreeD{} & \RTHthree{} \RTHthreeCI{} & \RTHthreeHolm{} \\
H4 & PVR $-$ PVR (radar masked), adverse weather & \RTAdvOursOffSedThreeD{} / \RTAdvOursRzeroOffSedThreeD{} & \RTHfour{} \RTHfourCI{} & \RTHfourHolm{} \\
H6 & PVR $-$ PVR (radar masked), all sequences & \RTOursOffSedThreeD{} / \RTOursRzeroOffSedThreeD{} & \RTHsix{} \RTHsixCI{} & \RTHsixHolm{} \\
\midrule
\multicolumn{5}{@{}l}{\textit{(ii) Exemplars and sensor panels}: zero-shot or 3-shot DirectDraw (sensor panels), claude-opus-5-5; two-sided, $m{=}\FMHolmM{}$} \\
H-F1 & KITTI-holdout140, Car BEV AP$_{\mathrm{R40}}$@0.7, \SubKHCarGT{} GT: 3-shot $-$ zero-shot & \FMKHKthree{} / \FMKHKzero{} & \FMHFone{} \FMHFoneCI{} & \FMHFoneHolm{}$^\dagger$ \\
H-S1 & K-Radar-test, zero-shot, Sedan BEV AP@0.5, \SubRTSedanGT{} GT: adding LiDAR & \FMRTCRLKzeroOffSedBEV{} / \FMRTCRKzeroOffSedBEV{} & \FMHSone{} \FMHSoneCI{} & \FMHSoneHolm{}$^\dagger$ \\
H-S2 & K-Radar-test, same cell: adding radar & \FMRTCRLKzeroOffSedBEV{} / \FMRTCLKzeroOffSedBEV{} & \FMHStwo{} \FMHStwoCI{} & \FMHStwoHolm{} \\
\midrule
\multicolumn{5}{@{}l}{\textit{(iii) Level and generation gap}: zero-shot DirectDraw on frames never scored before, claude-opus-5-6 $-$ claude-opus-5-5; $m{=}\OSGHolmM{}$} \\
H-G1 & KITTI, \OSGKTFrames{} frames, Car BEV AP$_{\mathrm{R40}}$@0.7, \OSGKTCarGT{} GT: difference (two-sided) & \OSGKTSix{} / \OSGKTFive{} & \OSGHone{} \OSGHoneCI{} & \OSGHoneHolm{}$^\dagger$ \\
H-G2 & KITTI, same cell: level above \OSGKTThreshold{} (one-sided) & \OSGKTSix{} \OSGKTSixCI{} & one-sided 95\% bound \SROneSidedKT{} & \OSGHtwoHolm{}$^\dagger$ \\
H-G3 & K-Radar, \OSGRTFiles{} files, Sedan BEV AP@0.5, \OSGRTSedGT{} GT: difference (two-sided) & \OSGRTSix{} / \OSGRTFive{} & \OSGHthree{} \OSGHthreeCI{} & \OSGHthreeHolm{}$^\dagger$ \\
H-G4 & K-Radar, same cell: level above \OSGRTThreshold{} (one-sided) & \OSGRTSix{} \OSGRTSixCI{} & one-sided 95\% bound \SROneSidedRT{} & \OSGHfourHolm{}$^\dagger$ \\
\midrule
\multicolumn{5}{@{}l}{\textit{(iv) Zoomed redraw}: KITTI frames never scored before, claude-opus-5-6; two-sided, one hypothesis} \\
H-Z1 & \OSZCFrames{} frames, Car BEV AP$_{\mathrm{R40}}$@0.7, \OSZCCarGT{} GT: redraw $-$ zero-shot DirectDraw & \OSZCRedraw{} / \OSZCKzero{} & \OSZCHone{} \OSZCHoneCI{} & \OSZCHonePraw{}$^\dagger$ \\
\bottomrule
\end{tabular}
\\[2pt]\parbox{\textwidth}{\scriptsize $\Delta$ in percentage points with 95\% cluster-bootstrap $t$-adjusted intervals; $^\dagger$ rejected at family-wise error \StatHolmAlpha{} (Holm within each study; H-Z1 is alone, unadjusted $p$). K-Radar AP in official geometry. H-G2 and H-G4 are one-sided tests of the level, decided by the Holm-adjusted $p$; the interval beside the AP is two-sided and may include the threshold, and the one-sided bound (unadjusted, computed later) is for information. H4 uses the \SubRTAdvSeq{} adverse-weather sequences (\SubRTAdvSedanGT{} GT). In (i), a sixth member is a failed measurement kept as a non-rejection, and H5 was removed by a rule fixed beforehand (Sec.~\ref{sec:protocol}).}
\end{table*}

%% file: tables/tab_lists.tex
\begin{table}[t]
\caption{Frame lists}
\label{tab:lists}
\centering\footnotesize\setlength{\tabcolsep}{2pt}
\begin{tabular}{@{}lrrl@{}}
\toprule
List & Frames & Drives$^\ast$ & Relation to other lists and priors \\
\midrule
KITTI val & \SRListValN{} & \SRListValDrives{} & no drive shared with train \\
\quad side view (first) & \SRListKSideN{} & \SRListKSideDrives{} & subset of val, drawn by hash \\
KITTI-holdout140 & \SRListKHN{} & \SRListKHDrives{} & train split, priors: other drives \\
Study (iii), KITTI & \SRListKGN{} & \SRListKGDrives{} & train split, priors: other drives \\
Study (iv), KITTI & \SRListKZN{} & \SRListKZDrives{} & train split, inside the priors \\
\midrule
K-Radar full list & \SRListFullN{} & \SRListFullSeq{} & test pool, \SRListFullPriorSeq{} prior seq. \\
\quad K-Radar-test & \SRListRTN{} & \SRListRTSeq{} & subset of the full list \\
\quad side view & \SRListSideN{} & \SRListSideSeq{} & subset, disjoint from the above \\
Study (iii), K-Radar & \SRListRGN{} & \SRListRGSeq{} & \SRListRGPriorSeq{} prior seq., \SRListRGPriorFiles{} prior files \\
\bottomrule
\end{tabular}
\\[2pt]\parbox{\columnwidth}{\scriptsize $^\ast$Sequences on K-Radar. No frame is in two lists except for the marked subsets. KITTI list (iv) shares \SRListKZSharedKG{} drives with (iii) and \SRListKZSharedKH{} with KITTI-holdout140.}
\end{table}

%% file: sections/5_experiments.tex
\section{Experiments}\label{sec:experiments}

\begin{figure*}[t]
\centering
\input{figs/fig_qual_ral.tex}
\caption{Examples (post hoc, illustrative; claude-opus-5-6 DirectDraw). GT and predictions were overlaid after inference. (a)~KITTI-holdout140: the same zero-shot Car labels on the camera image and the BEV; one licence plate is blurred. (b)--(d)~K-Radar-test in normal weather, light snow and fog: Sedan boxes in the scored region; the panels end at 50\,m, short of that region. LiDAR BEV: Cam+LiDAR+Radar labels and the LiDAR detector trained on them; radar BEV: Cam+Radar labels and the 4D-radar detector trained on them, each trained without the sequence shown. The last panel enlarges a car of (b) whose label and detector box disagree in heading. In (d) the camera shows no vehicle; the LiDAR-side boxes mark both GT Sedans within 50\,m and the Cam+Radar labels miss the nearest. A fixed rule on GT and metadata chose the K-Radar frames (all shown) and two KITTI frames (one shown).}
\label{fig:qual}
\end{figure*}
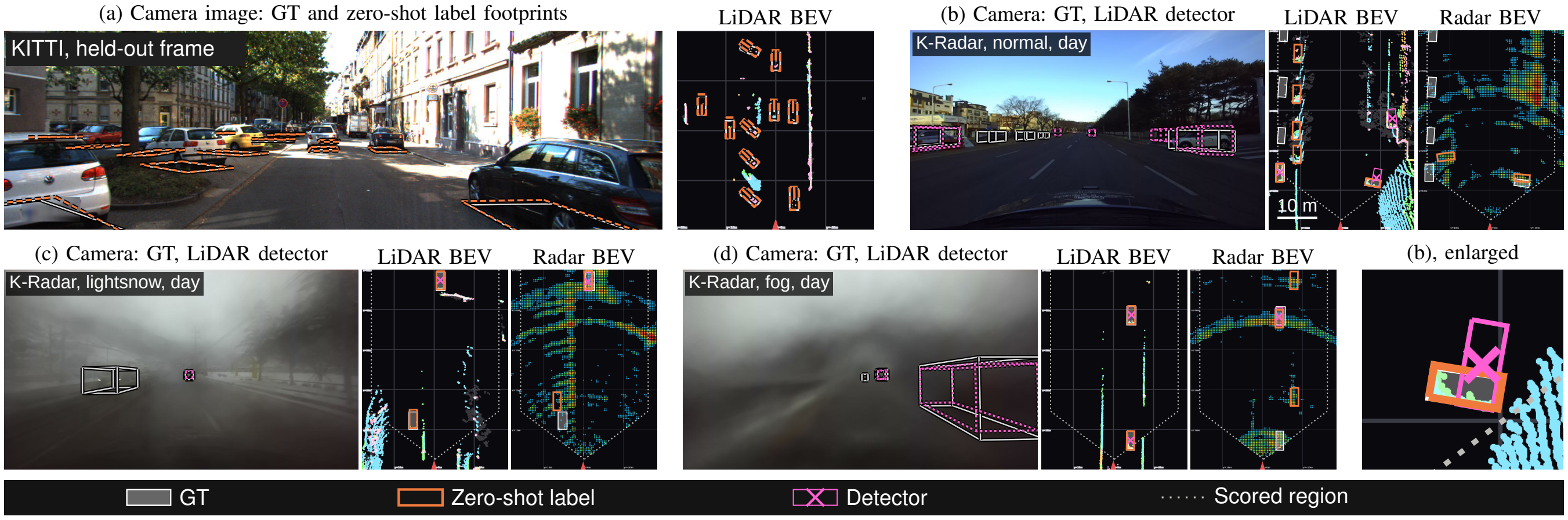

\input{tables/tab_main}

\subsection{Accuracy of the Drawn Boxes}\label{sec:exp-main}

\textbf{Level} (exploratory, Table~\ref{tab:main}).
Zero-shot claude-opus-5-6 reached \OSKTSixKzero{} Car BEV AP at IoU 0.7 on KITTI val and \OSRTSix{} Sedan BEV AP at IoU 0.5 on the K-Radar full list.
In the pre-specified tests on frames that we had never scored, its level exceeded \OSGKTThreshold{} on KITTI (one-sided 95\% lower bound \SROneSidedKT{}) and \OSGRTThreshold{} on K-Radar (\SROneSidedRT{}).

\textbf{Model version.}
These levels belong to one model version. On identical requests, claude-opus-5-6 exceeded its predecessor claude-opus-5-5 by \OSGHone{} \OSGHoneCI{} BEV AP points on KITTI and \OSGHthree{} \OSGHthreeCI{} on the \SRListRGN{} K-Radar files of study (iii) (Table~\ref{tab:confirmatory}; \SRTrueGap{} \SRTrueGapCI{} in true geometry). Without the near frames the KITTI difference is \SRKGFar{} \SRKGFarCI{} (\SRKGFarFrames{} frames, \SRKGFarGT{} GT; post hoc).
At IoU 0.5 the two are much closer on KITTI val (\OSKTSixKzeroBEVFifty{} against \OSKTFiveKzeroBEVFifty{}): the older one finds most cars but places them less tightly.

\textbf{2D-prompt baseline.}
Our own implementation of an automatic 2D-prompt labeler reached \TBBaseBEV{} BEV AP at IoU 0.7 on KITTI val (\TBEmptyFrames{} frames without a box count as empty). Zero-shot claude-opus-5-6 exceeded it by \TBMinusBEV{} \TBMinusBEVCI{} ($p{=}\TBMinusBEVPraw$; the contrast fixed before scoring), whereas claude-opus-5-5 stayed far below it (\TBMinusFiveBEV{} \TBMinusFiveBEVCI{}).
The baseline is far cheaper: detection and segmentation took \TBMaskSec{}\,s per frame on a local GPU.

\textbf{Which errors remain in the footprint} (post hoc).
\emph{Position.} At BEV IoU 0.5, \SRCtrSixMatch{}\% of all \SRCtrGT{} labeled cars of KITTI val are matched (\RVKTPairs{} pairs). Over these pairs the median absolute error of the box center is \SRCtrSixLonMed{}\,m along the car and \SRCtrSixLatMed{}\,m across it (90th percentiles \SRCtrSixLonNinety{} and \SRCtrSixLatNinety{}\,m), against \SRCtrFiveLonMed{} and \SRCtrFiveLatMed{}\,m for claude-opus-5-5, which matches \SRCtrFiveMatch{}\%. From below 20\,m to beyond 40\,m the errors grow from \SRCtrSixLonMedNear{} and \SRCtrSixLatMedNear{}\,m to \SRCtrSixLonMedFar{} and \SRCtrSixLatMedFar{}\,m, and the matched share falls from \SRCtrSixMatchNear{}\% to \SRCtrSixMatchFar{}\%.
\emph{Heading.} BEV and 3D IoU cannot see a swap of front and rear. The heading was off by more than $90^\circ$ in \RVHeadFiveFlip{}\% of the pairs of claude-opus-5-5 and \RVHeadSixFlip{}\% of those of claude-opus-5-6, while the median error of the axis was close to $1^\circ$ for both.
\emph{Size.} Replacing the drawn length and width by the train medians left the AP of the newer model without a detectable change (drawn minus median \RVSizeSix{} \RVSizeSixCI{}) and raised that of the older one (\RVSizeFive{} \RVSizeFiveCI{}), so we found no benefit from the drawn size.

\textbf{Output format} (exploratory).
On the \OFFrames{} frames of the first side-view contrast (\OFGT{} GT) we sent the same images again with one change: the VLM returns center, length, width and heading angle instead of the edge midpoints and the width, both five degrees of freedom. BEV AP was \OFMidBEV{} with midpoints and \OFDirBEV{} with the direct format (\OFDiffBEV{} \OFDiffBEVCI{}, the primary contrast); the share of reversed headings (\OFMidFlip{}\% and \OFDirFlip{}\%) and the median center error (\OFMidCentre{} and \OFDirCentre{}\,m on cars found by both) were close as well, and no answer was invalid in either format. The midpoint answers come from the val run eight days earlier; each format ran once. We claim no advantage for ours.

\subsection{Correcting Height and Footprint}\label{sec:exp-sideview}

\input{tables/tab_vertical}

\begin{figure}[t]
\centering
\includegraphics[width=\columnwidth]{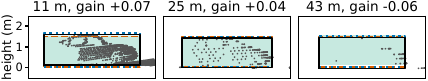}
\caption{Side sections of three KITTI val cars with GT (green), prior (orange, dashed), calibrated LiDAR (blue, dotted) and side-view heights (black); grey: LiDAR points. Overlaid after inference. Titles: range and gain in vertical overlap over the prior. A fixed rule took the 75th percentile of the gain below 20\,m, the median up to 40\,m and the 5th percentile beyond, a failure: with few points, the side view is worse than the prior.}
\label{fig:vertical}
\end{figure}

\textbf{Heights from side views} (exploratory).
With prior heights, KITTI 3D AP is only \OSVAPrior{}, although BEV AP is \OSVAPriorBEV{}.
Side-view heights raised it to \OSVAVZ{} on all val frames, \OSVAVZMinusCal{} \OSVAVZMinusCalCI{} above the calibrated LiDAR rule. The contrast written down before generation, on a subset of \OSVFrames{} frames (\OSVGT{} GT), gave \OSVVZMinusCal{} \OSVVZMinusCalCI{}.
Heights also enter the evaluator's difficulty filter. With one common filter the 3D gain remains (Table~\ref{tab:vertical}a, Fig.~\ref{fig:vertical}); BEV AP still differs in the second decimal because the LiDAR and camera axes are not exactly parallel, so that a change of height moves the footprint in the evaluator's camera frame by up to \SRPlaneShift{}\,m.

\emph{Share of the vertical error} (post hoc). In the matched pairs we replaced one component of the box at a time by its GT value (Table~\ref{tab:vertical}b). With prior or calibrated heights, the vertical component is by far the largest single source of lost 3D AP; after the side-view step, vertical and horizontal center errors weigh about the same.

\emph{Is the step specific to DirectDraw?}
Not in this comparison. Applied unchanged to the boxes of the 2D-prompt baseline, it raised 3D AP to \SBSideThreeD{}, \SBSideMinusCalThreeD{} \SBSideMinusCalThreeDCI{} above the calibrated LiDAR rule (Holm $p$ \SBSideMinusCalHolm{}). With side-view heights on both, DirectDraw leads by \SBDDMinusBaseThreeD{} \SBDDMinusBaseThreeDCI{} 3D points ($p{=}\SBDDMinusBaseThreeDPraw$; the contrast fixed before generation); with calibrated heights on both, its lead of \TBMinusCalThreeD{} \TBMinusCalThreeDCI{} was not resolved.

\emph{K-Radar.} On \OSVRFiles{} files (\OSVRGT{} GT), side-view heights exceeded the calibrated LiDAR rule by \OSVRVFMinusCal{} \OSVRVFMinusCalCI{} 3D AP points (Holm $p$ \OSVRVFMinusCalHolm{}), but the gain over the prior heights, \OSVRVFMinusPrior{} \OSVRVFMinusPriorCI{}, was not significant.
Errors are several times larger for every source, \RVRTUncertain{}\% of the pairs keep the prior (KITTI: \RVKTUncertain{}\%), and the GT bottom deviates from the reference plane by a median of \RVRTPlane{}\,m (KITTI: \RVKTPlane{}\,m), which is consistent with one global plane being a poor vertical reference. We therefore claim vertical geometry as a correctable source of error on KITTI, and leave K-Radar open.

\textbf{Zoomed redraw.}\label{sec:exp-pipeline}
On frames never scored before (\OSZCCarGT{} GT), this step raised the BEV AP of claude-opus-5-6 from \OSZCKzero{} to \OSZCRedraw{} (H-Z1 \OSZCHone{} \OSZCHoneCI{}, pre-specified).
Leaving out one of \RVLooDrives{} drives at a time, the gain stayed between \RVLooMin{} and \RVLooMax{}; without the near frames (\RVZFarFrames{} frames, \RVZFarGT{} GT remain) it was \RVZFar{} \RVZFarCI{} (post hoc).
With claude-opus-5-5 the step added \CFOKTRedraw{} \CFOKTRedrawCI{} points on KITTI-holdout140 (exploratory), but no gain was detected on K-Radar-test (\CFORTRedraw{} \CFORTRedrawCI{}).

\subsection{From Labels to Detectors}\label{sec:exp-students}

\input{tables/tab_transfer}
\input{tables/tab_detectors}

\textbf{Which gains carry over} (exploratory; Table~\ref{tab:transfer}).
Replacing calibrated LiDAR heights by side-view heights in the training labels raised the 3D AP of SECOND from \HBCalThreeD{} to \OSSPVlmThreeD{}, \HBSideMinusCalThreeD{} \HBSideMinusCalThreeDCI{} (contrast fixed before scoring); cross-labeling within val had given \OSSVStudentMinusCalStudentThreeD{} \OSSVStudentMinusCalStudentThreeDCI{}.
Adding the zoomed redraw changed detector AP by \OSPRMinusVlm{} \OSPRMinusVlmCI{} (BEV) and \OSPRMinusVlmThreeD{} \OSPRMinusVlmThreeDCI{} (3D): the gain of the labels was not shown to carry over.
Nor was the lead of DirectDraw over the 2D-prompt baseline shown to carry over. With calibrated LiDAR heights in both label sets, SECOND reached \HBCalBEV{} BEV AP on DirectDraw labels and \BSBaseBEV{} on baseline labels, \BSDiffBEV{} \BSDiffBEVCI{} (contrast fixed before scoring); the baseline had been tuned on manual labels of \TBDevFrames{} train frames. The score filter keeps more baseline boxes, so the sets differ in more than footprints. In neither comparison did we detect a better detector from labels with higher footprint AP.

\textbf{Distance to manual labels.}
SECOND trained on VLM labels only, with side-view heights, stood \OSSPVlmMinusHuman{} \OSSPVlmMinusHumanCI{} BEV and \OSSPVlmMinusHumanThreeD{} \OSSPVlmMinusHumanThreeDCI{} 3D points from training on all manual labels. Over three training seeds, 3D AP ranged from \SRSeedVlmThreeDMin{} to \SRSeedVlmThreeDMax{} with VLM labels and from \SRSeedHumanThreeDMin{} to \SRSeedHumanThreeDMax{} with manual ones; the tables use the first seed.
The \RVLabN{} VLM boxes that pass the score filter, matched to the hard set (\RVLabGT{} GT) at BEV IoU 0.7, contain \SRLabTP{} true and \SRLabFP{} false positives; the other \SRLabIgnored{} fall on objects outside the hard set or in ignored regions and are not counted, as in the KITTI evaluator. Precision is \RVLabPSeventy{}\% and recall \RVLabRSeventy{}\%, falling to \RVLabPSeventyFar{}\% and \RVLabRSeventyFar{}\% beyond 40\,m (post hoc).

\begin{figure}[t]
\centering
\includegraphics[width=\columnwidth]{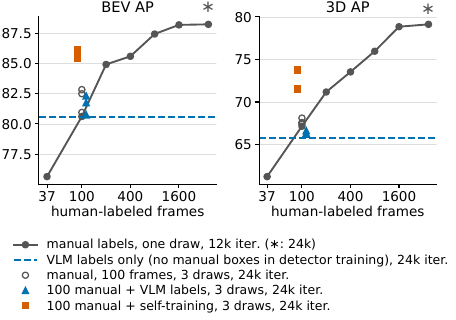}
\caption{Car AP$_{\mathrm{R40}}$ at IoU 0.7 on KITTI val against the number of manually labeled train frames (exploratory). Draws are different sets of \OSSPHumanHundredN{} frames, not training seeds. The line uses half the training iterations of the markers, except at its last point, so the two are not directly comparable. The annotation pipeline uses class statistics derived from labeled training data.}
\label{fig:budget}
\end{figure}

\textbf{With \OSSPHumanHundredN{} manually labeled frames} (exploratory).
We trained SECOND on \OSSPHumanHundredN{} manually labeled frames alone, with VLM labels on the other \SRRestFrames{} train frames, and with pseudo-labels (score at least 0.30) that the detector of the same \OSSPHumanHundredN{} frames gave to those frames (self-training). All runs take \SRIters{} iterations, sample all frames uniformly, and use the same training seed; we repeat them for three draws of the \OSSPHumanHundredN{} frames and average.
Adding VLM labels gave no detectable gain: AP changed by \HBVlmMinusHumanBEV{} \HBVlmMinusHumanBEVCI{} in BEV ($p{=}\HBVlmMinusHumanBEVPraw$; the primary contrast) and \HBVlmMinusHumanThreeD{} \HBVlmMinusHumanThreeDCI{} in 3D (\SRDrawVlmMinusHumanThreeDMin{} to \SRDrawVlmMinusHumanThreeDMax{} over the draws).
Self-training raised 3D AP by \HBSelfMinusHumanThreeD{} \HBSelfMinusHumanThreeDCI{} (\SRDrawSelfMinusHumanThreeDMin{} to \SRDrawSelfMinusHumanThreeDMax{}), and mixing in VLM labels stood \HBVlmMinusSelfThreeD{} \HBVlmMinusSelfThreeDCI{} from it (Holm $p{=}\HBVlmMinusSelfThreeDHolm$; BEV \HBVlmMinusSelfBEV{} \HBVlmMinusSelfBEVCI{}, Holm $p{=}\HBVlmMinusSelfBEVHolm$).
With few manual frames, self-training thus outperformed the mixing strategy that we tested, in which only \OSSPHumanHundredN{} of the \OSSPTrainFrames{} frames carry manual boxes; we did not test weighting or filtering (Fig.~\ref{fig:budget}).

\textbf{K-Radar} (exploratory; Table~\ref{tab:students}b).
Under cross-labeling, no difference between VLM and manual labels was detected for the 4D-radar detector (\OSSRRadarMinusHuman{} \OSSRRadarMinusHumanCI{}) or the LiDAR detector (\OSSRLidarMinusHuman{} \OSSRLidarMinusHumanCI{}) in official geometry, nor in true geometry (\SRTrueDetRadar{} \SRTrueDetRadarCI{} and \SRTrueDetLidar{} \SRTrueDetLidarCI{}). The intervals contain practically relevant losses and gains, so this is not equivalence.
Trained on labels drawn without the LiDAR panel, the 4D-radar detector reached \OSCSRadar{} against \OSSRHumanRadar{} with manual labels (\OSCSRadarMinusHuman{} \OSCSRadarMinusHumanCI{}).

\input{tables/tab_stages}

\subsection{Sensor Inputs, Exemplars and Structure}\label{sec:exp-kradar}

\input{tables/tab_heldout}

\textbf{Sensor panels.}
Adding the LiDAR panel to Cam+Radar raised K-Radar BEV AP by \FMHSone{} \FMHSoneCI{} with the older model (H-S1, pre-specified) and by \OSRKSixAddLidar{} \OSRKSixAddLidarCI{} with the newer one (Table~\ref{tab:heldout}b).
Our radar panel is a maximum-power BEV without Doppler; the following holds for this rendering and for these labels only. Adding it to Cam+LiDAR changed BEV AP by \FMHStwo{} \FMHStwoCI{} (H-S2, not rejected) and \OSRKSixAddRadar{} \OSRKSixAddRadarCI{} in official geometry. The 90\% TOST intervals, \FMHStwoTOSTCI{} and \OSRKSixTOSTCI{}, lie inside a margin of $\pm$\FMHStwoTOSTMargin{}\,pp set beforehand from a power calculation, which is too wide to exclude an effect of practical size.
In true geometry the older model gives \SRTrueFiveAddRadar{} \SRTrueFiveAddRadarCI{}, but the newer one \SRTrueSixAddRadar{} \SRTrueSixAddRadarCI{} (unadjusted $p{=}\SRTrueSixAddRadarPraw$; post hoc). This may indicate a small benefit, but it depends on the evaluator geometry and needs a confirmatory test. Adding LiDAR gives \SRTrueFiveAddLidar{} \SRTrueFiveAddLidarCI{} and \SRTrueSixAddLidar{} \SRTrueSixAddLidarCI{} there.

\textbf{Exemplars.}\label{sec:exp-kitti}
Three solved scenes added \FMHFone{} \FMHFoneCI{} points with the older model (H-F1, pre-specified) and \OSKHSixKthreeMinusKzero{} \OSKHSixKthreeMinusKzeroCI{} with the newer one (difference of the gains \RVDiD{} \RVDiDCI{}, post hoc). On a development list, controls with shuffled answers or without example images did not resolve the source of the gain.

\textbf{Multi-step pipeline.}
PVR exceeded its own unfiltered proposals (H1), but its advantage over DirectDraw in 3D AP was \RTHthree{} \RTHthreeCI{} with the older model (H3) and \OSPHthree{} \OSPHthreeCI{} with the newer: superiority of either is not established.
On \OSQCarGT{} GT cars of an exposed KITTI development list, PVR with the newer model led by \OSQPVRMinusDirect{} \OSQPVRMinusDirectCI{} BEV points at IoU 0.7, a result that needs confirmation.
Hiding the radar values of the evidence card had no detectable effect (H4, H6).

\subsection{Use, Repeatability and Cost}\label{sec:exp-use}
\emph{Accepting boxes without review} (exploratory). With a score threshold set for 90\% precision on one half of the KITTI val drives and applied to the other, \OSSACovVlm{}\% \OSSACovVlmCI{} of the evaluated Car boxes were accepted at \OSSAPrecVlm{}\% \OSSAPrecVlmCI{} precision (BEV IoU 0.7, hard set), short of the target. The denominator is predicted boxes, not cars, and missed cars still need a search, so this is no estimate of saved review time.
\emph{Sequences} (exploratory). Linking boxes over K-Radar sequences raised BEV AP by \OSTTrackMinusAll{} \OSTTrackMinusAllCI{} without a new call, with settings selected on the labels of the other half of the sequences. Labeling only every tenth file and interpolating in world coordinates changed AP by \OSTITenMinusAll{} \OSTITenMinusAllCI{}. \emph{Repeated calls.} Sending \OSRFrames{} identical zero-shot requests again changed KITTI BEV AP by \OSRRepeatMinusFirst{} \OSRRepeatMinusFirstCI{} for claude-opus-5-6; the older model moved by \TRDiff{} \TRDiffCI{} on \TRFrames{} frames.
\emph{Cost.} On KITTI val, a zero-shot call of claude-opus-5-6 took a median of \OSLACostKTSec{}\,s and cost \$\OSLACostKTUSD{} on average as metered by the client, and the side-view call \OSLACostKTSideSec{}\,s and \$\OSLACostKTSideUSD{}. No request of the claude-opus-5-6 runs on the full lists and held-out subsets stayed unanswered.

\textbf{Release.}
We will release code, frame lists, prompts, sealed predictions with the response metadata (served model id, date, retries), renderer settings, evaluator versions and the registration commits, anonymized during review.

%% file: figs/fig_qual_ral.tex
\definecolor{qGT}{HTML}{FFFFFF}\definecolor{qDD0}{HTML}{F07A3C}\definecolor{qDET}{HTML}{FF5FD2}\definecolor{qROI}{HTML}{BDBCB7}
\newlength{\qualHa}\newlength{\qualHb}\newlength{\qualLg}
\setlength{\qualLg}{22.9mm}%
\setlength{\qualHa}{\dimexpr(\textwidth-5.5mm)*1000/7583\relax}%
\setlength{\qualHb}{\dimexpr(\textwidth-\qualLg-6mm)*1000/6551\relax}%
\newcommand{\qualTitles}[2]{%
  \node[anchor=south, yshift=0.7mm] at ($(#1.north west)!0.2714!(#1.north east)$) {(#2) Camera: GT, LiDAR detector};
  \node[anchor=south, yshift=0.7mm] at ($(#1.north west)!0.6600!(#1.north east)$) {LiDAR BEV};
  \node[anchor=south, yshift=0.7mm] at ($(#1.north west)!0.8886!(#1.north east)$) {Radar BEV};}
\begin{tikzpicture}[inner sep=0pt, outer sep=0pt, font=\scriptsize]
\node[anchor=south west] (rb) at (0,0) {\includegraphics[height=\qualHb]{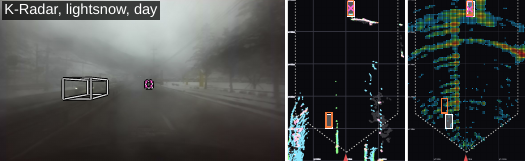}};
\node[anchor=south west] (rc) at ($(rb.south east)+(3mm,0)$) {\includegraphics[height=\qualHb]{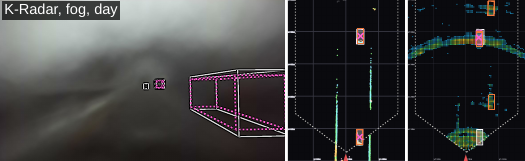}};
\qualTitles{rb}{c}
\qualTitles{rc}{d}
\node[anchor=south west] (zb) at ($(rc.south east)+(3mm,0)$) {\includegraphics[width=\qualLg, height=\qualHb, trim=169.9bp 11.3bp 65.4bp 49.0bp, clip]{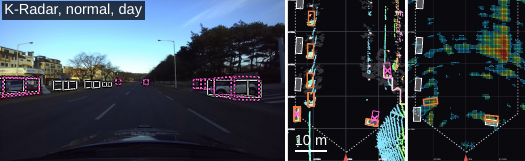}};
\node[anchor=south, yshift=0.7mm] at (zb.north) {(b), enlarged};
\coordinate (lgA) at (0,-5.2mm);
\fill[black!92] (lgA) rectangle ($(zb.south east)+(0,-1.2mm)$);
\filldraw[draw=qGT, fill=qGT, fill opacity=0.35, line width=0.45pt] ($(lgA)+(14mm,1.1mm)$) rectangle ++(5.0mm,1.8mm);
\node[anchor=west, text=white, font=\scriptsize\sffamily] at ($(lgA)+(20mm,2.0mm)$) {GT};
\draw[color=qDD0, line width=0.8pt] ($(lgA)+(45mm,1.1mm)$) rectangle ++(5.0mm,1.8mm);
\node[anchor=west, text=white, font=\scriptsize\sffamily] at ($(lgA)+(51mm,2.0mm)$) {Zero-shot label};
\draw[color=qDET, line width=0.4pt] ($(lgA)+(90mm,1.1mm)$) rectangle ++(5.0mm,1.8mm);
\draw[color=qDET, line width=0.8pt] ($(lgA)+(91.5mm,1.0mm)$) -- ++(2.0mm,2.0mm) ($(lgA)+(91.5mm,3.0mm)$) -- ++(2.0mm,-2.0mm);
\node[anchor=west, text=white, font=\scriptsize\sffamily] at ($(lgA)+(96mm,2.0mm)$) {Detector};
\draw[color=qROI, line width=0.6pt, dotted] ($(lgA)+(132mm,2.0mm)$) -- ++(5.0mm,0);
\node[anchor=west, text=white, font=\scriptsize\sffamily] at ($(lgA)+(138mm,2.0mm)$) {Scored region};
\node[anchor=south west] (kc) at ($(rb.north west)+(0,4.6mm)$) {\includegraphics[height=\qualHa, trim=0.44bp 0.68bp 0.80bp 0.32bp, clip]{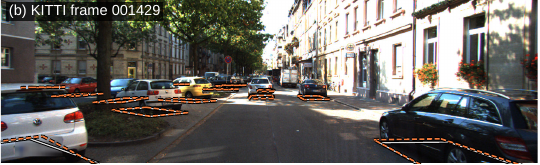}};
\node[anchor=south west] (kb) at ($(kc.south east)+(1.5mm,0)$) {\includegraphics[height=\qualHa, trim=0.32bp 0.68bp 0.44bp 0.32bp, clip]{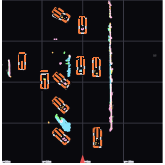}};
\node[anchor=south west] (ra) at ($(kb.south east)+(4mm,0)$) {\includegraphics[height=\qualHa]{figs/qual_kradar_det_normal.pdf}};
\qualTitles{ra}{b}
\fill[black!88] ($(kc.north west)+(0.2mm,-0.2mm)$) rectangle ($(kc.north west)+(27.5mm,-4.0mm)$);
\node[anchor=west, text=white, font=\scriptsize\sffamily] at ($(kc.north west)+(0.8mm,-2.1mm)$) {KITTI, held-out frame};
\node[anchor=south, yshift=0.7mm] at (kc.north) {(a) Camera image: GT and zero-shot label footprints};
\node[anchor=south, yshift=0.7mm] at (kb.north) {LiDAR BEV};
\end{tikzpicture}%

%% file: tables/tab_main.tex
\begin{table}[t]
\caption{Accuracy of the drawn boxes on the full lists (exploratory)}
\label{tab:main}
\centering\footnotesize\setlength{\tabcolsep}{2.6pt}
\begin{tabular}{@{}lccc@{}}
\toprule
(a) KITTI val, Car & BEV@0.7 & 3D@0.7 & BEV@0.5 \\
\midrule
2D-prompt baseline (ours) & \TBBaseBEV{} {\scriptsize \TBBaseBEVBootCI{}} & \TBBaseThreeD{} & \TBBaseBEVFifty{} \\
\quad calibrated LiDAR heights & \TBBaseCalBEV{} & \TBBaseCalThreeD{} & \TBBaseCalBEVFifty{} \\
\quad side-view heights & \SBSideBEV{} & \SBSideThreeD{} & -- \\
claude-opus-5-5, zero-shot & \OSKTFiveKzero{} {\scriptsize \OSKTFiveKzeroCI{}} & \OSKTFiveKzeroThreeD{} & \OSKTFiveKzeroBEVFifty{} \\
claude-opus-5-5, 3-shot & \OSKTFiveKthree{} {\scriptsize \OSKTFiveKthreeCI{}} & \OSKTFiveKthreeThreeD{} & \OSKTFiveKthreeBEVFifty{} \\
claude-opus-5-6, zero-shot & \OSKTSixKzero{} {\scriptsize \OSKTSixKzeroCI{}} & \OSKTSixKzeroThreeD{} & \OSKTSixKzeroBEVFifty{} \\
\quad calibrated LiDAR heights & \TBDDCalBEV{} & \TBDDCalThreeD{} & \TBDDCalBEVFifty{} \\
\quad side-view heights & \TBDDSideBEV{} & \TBDDSideThreeD{} & \TBDDSideBEVFifty{} \\
\midrule
(b) K-Radar, Sedan & BEV, official & BEV, true & 3D, official \\
\midrule
claude-opus-5-5, zero-shot & \OSRTFive{} {\scriptsize \OSRTFiveCI{}} & \OSRTFiveTrue{} & \OSRTFiveThreeD{} \\
claude-opus-5-6, zero-shot & \OSRTSix{} {\scriptsize \OSRTSixCI{}} & \OSRTSixTrue{} & \OSRTSixThreeD{} \\
\quad Cam+Radar panels only & \OSCRCamRad{} {\scriptsize \OSCRCamRadCI{}} & \OSCRCamRadTrue{} & \OSCRCamRadThreeD{} \\
\bottomrule
\end{tabular}
\\[2pt]\parbox{\columnwidth}{\scriptsize Prior heights unless stated. BEV AP changes with the heights because they change the projected 2D box, on which the evaluator decides what to ignore; see Table~\ref{tab:vertical}a for a common 2D box. (a)~\OSKTFrames{} frames, \OSKTCarGT{} Car GT. (b)~\OSRTFiles{} files of \OSRTSeq{} sequences, \OSRTSedGT{} Sedan GT, IoU 0.5; Cam+LiDAR+Radar panels unless stated.}
\end{table}

%% file: tables/tab_vertical.tex
\begin{table}[t]
\caption{Vertical errors and recovered 3D AP (post hoc)}
\label{tab:vertical}
\centering\footnotesize\setlength{\tabcolsep}{3pt}
\begin{tabular}{@{}lcccccc@{}}
\toprule
(a) & \multicolumn{4}{c}{Median absolute error (m)} & \multicolumn{2}{c}{AP, common mask} \\
\cmidrule(lr){2-5}\cmidrule(l){6-7}
 & center & height & top & bottom & BEV & 3D \\
\midrule
\multicolumn{7}{@{}l}{\textit{KITTI val}, Car, \RVKTPairs{} pairs} \\
Prior & \RVKTPriorCentre{} & \RVKTPriorHeight{} & \RVKTPriorTop{} & \RVKTPriorBottom{} & \RVKTPriorCommonBEV{} & \RVKTPriorCommonThreeD{} \\
Calibrated LiDAR & \RVKTCalCentre{} & \RVKTCalHeight{} & \RVKTCalTop{} & \RVKTCalBottom{} & \RVKTCalCommonBEV{} & \RVKTCalCommonThreeD{} \\
Side view & \RVKTSideCentre{} & \RVKTSideHeight{} & \RVKTSideTop{} & \RVKTSideBottom{} & \RVKTSideCommonBEV{} & \RVKTSideCommonThreeD{} \\
\multicolumn{7}{@{}l}{\textit{K-Radar}, Sedan, \OSVRFiles{} files, \RVRTPairs{} pairs} \\
Prior & \RVRTPriorCentre{} & \RVRTPriorHeight{} & \RVRTPriorTop{} & \RVRTPriorBottom{} & -- & -- \\
Calibrated LiDAR & \RVRTCalCentre{} & \RVRTCalHeight{} & \RVRTCalTop{} & \RVRTCalBottom{} & -- & -- \\
Side view & \RVRTSideCentre{} & \RVRTSideHeight{} & \RVRTSideTop{} & \RVRTSideBottom{} & -- & -- \\
\midrule
(b) KITTI val & \multicolumn{5}{c}{3D AP with this component taken from the GT} & none \\
\cmidrule(lr){2-6}
 & $z$ and $h$ & $x,y$ & $l,w$ & \multicolumn{2}{c}{heading} & \\
\midrule
Prior & \SRSwapPriorVertical{} & \SRSwapPriorCentre{} & \SRSwapPriorSize{} & \multicolumn{2}{c}{\SRSwapPriorHeading{}} & \OSVAPrior{} \\
Calibrated LiDAR & \SRSwapCalVertical{} & \SRSwapCalCentre{} & \SRSwapCalSize{} & \multicolumn{2}{c}{\SRSwapCalHeading{}} & \OSVACal{} \\
Side view & \SRSwapSideVertical{} & \SRSwapSideCentre{} & \SRSwapSideSize{} & \multicolumn{2}{c}{\SRSwapSideHeading{}} & \OSVAVZ{} \\
\bottomrule
\end{tabular}
\\[2pt]\parbox{\columnwidth}{\scriptsize claude-opus-5-6 zero-shot footprints; one-to-one pairs with GT cars of any difficulty, fixed once at BEV IoU $\ge$ 0.5; missed objects excluded. Common mask: Car AP$_{\mathrm{R40}}$@0.7 when the three sources share one projected 2D box, so that the difficulty filter is the same. (b)~Oracle analysis in the same pairs; unmatched boxes stay as drawn.}
\end{table}

%% file: tables/tab_transfer.tex
\begin{table}[t]
\caption{Change of the labels and of a detector trained on them}
\label{tab:transfer}
\centering\footnotesize\setlength{\tabcolsep}{2.5pt}
\begin{tabular}{@{}llcc@{}}
\toprule
What changes & AP & Labels & SECOND on val \\
\midrule
Calibrated LiDAR & 3D & \OSVACal{} $\rightarrow$ \OSVAVZ{} & \HBCalThreeD{} $\rightarrow$ \OSSPVlmThreeD{} \\
$\rightarrow$ side view & & \OSVAVZMinusCal{} {\scriptsize \OSVAVZMinusCalCI{}} & \HBSideMinusCalThreeD{} {\scriptsize \HBSideMinusCalThreeDCI{}} \\[1pt]
Zoomed redraw & BEV & \OSZCKzero{} $\rightarrow$ \OSZCRedraw{} & \OSSPVlm{} $\rightarrow$ \OSPRVlm{} \\
added & & \OSZCHone{} {\scriptsize \OSZCHoneCI{}}$^\dagger$ & \OSPRMinusVlm{} {\scriptsize \OSPRMinusVlmCI{}} \\[1pt]
2D-prompt $\rightarrow$ & BEV & \TBBaseBEV{} $\rightarrow$ \OSKTSixKzero{} & \BSBaseBEV{} $\rightarrow$ \HBCalBEV{} \\
DirectDraw & & \TBMinusBEV{} {\scriptsize \TBMinusBEVCI{}} & \BSDiffBEV{} {\scriptsize \BSDiffBEVCI{}} \\
\bottomrule
\end{tabular}
\\[2pt]\parbox{\columnwidth}{\scriptsize KITTI Car, IoU 0.7. Labels are scored on val, or ($^\dagger$, pre-specified) on the \OSZCFrames{} frames of study (iv); detectors are trained on labels of the train split, in the redraw block with side-view heights. The two columns use different frames, so their ratio is not a transfer rate. Last block: both detectors use calibrated LiDAR heights; the label AP is with prior heights.}
\end{table}

%% file: tables/tab_detectors.tex
\begin{table}[t]
\caption{Detectors trained on drawn and human labels (exploratory)}
\label{tab:students}
\centering\footnotesize\setlength{\tabcolsep}{2pt}
\begin{tabular}{@{}lcc@{}}
\toprule
(a) KITTI train $\rightarrow$ val & BEV@0.7 & 3D@0.7 \\
\midrule
VLM, side-view heights & \OSSPVlm{} {\scriptsize \OSSPVlmCI{}} & \OSSPVlmThreeD{} {\scriptsize \OSSPVlmThreeDCI{}} \\
VLM, calibrated LiDAR heights & \HBCalBEV{} & \HBCalThreeD{} \\
2D-prompt, calibrated heights & \BSBaseBEV{} & \BSBaseThreeD{} \\
VLM, redraw + side-view heights & \OSPRVlm{} {\scriptsize \OSPRVlmCI{}} & \OSPRVlmThreeD{} {\scriptsize \OSPRVlmThreeDCI{}} \\
\midrule
Human, \OSSPHumanHundredN{} frames$^\ast$ & \HBHumanBEV{} {\scriptsize \HBHumanBEVCI{}} & \HBHumanThreeD{} {\scriptsize \HBHumanThreeDCI{}} \\
\quad + VLM labels$^\ast$ & \HBVlmBEV{} {\scriptsize \HBVlmBEVCI{}} & \HBVlmThreeD{} {\scriptsize \HBVlmThreeDCI{}} \\
\quad + self-training$^\ast$ & \HBSelfBEV{} {\scriptsize \HBSelfBEVCI{}} & \HBSelfThreeD{} {\scriptsize \HBSelfThreeDCI{}} \\
Human, \OSSPHumanEightHundredN{} frames & \OSSPHumanEightHundred{} {\scriptsize \OSSPHumanEightHundredCI{}} & \OSSPHumanEightHundredThreeD{} \\
Human, all frames & \OSSPHuman{} {\scriptsize \OSSPHumanCI{}} & \OSSPHumanThreeD{} {\scriptsize \OSSPHumanThreeDCI{}} \\
\midrule
(b) K-Radar full list & LiDAR det. & 4D-radar det. \\
\midrule
VLM, Cam+LiDAR+Radar & \OSSRLidar{} {\scriptsize \OSSRLidarCI{}} & \OSSRRadar{} {\scriptsize \OSSRRadarCI{}} \\
VLM, Cam+Radar & \OSCSLidar{} {\scriptsize \OSCSLidarCI{}} & \OSCSRadar{} {\scriptsize \OSCSRadarCI{}} \\
Human & \OSSRHumanLidar{} {\scriptsize \OSSRHumanLidarCI{}} & \OSSRHumanRadar{} {\scriptsize \OSSRHumanRadarCI{}} \\
\bottomrule
\end{tabular}
\\[2pt]\parbox{\columnwidth}{\scriptsize VLM: claude-opus-5-6, zero-shot footprints unless redrawn; prior heights in (b). (a)~SECOND, Car AP$_{\mathrm{R40}}$, \OSSPCarGT{} GT, first training seed; $^\ast$mean over three draws of the human frames, not over training seeds; the added labels cover all other train frames. The row with \OSSPHumanEightHundredN{} frames has half the training iterations. (b)~Cross-labeling, official Sedan BEV AP@0.5, \OSSRSedGT{} GT, one seed.}
\end{table}

%% file: tables/tab_stages.tex
\begin{table}[t]
\caption{K-Radar evaluator stages, Sedan BEV AP@0.5 (post hoc)}
\label{tab:stages}
\centering\footnotesize\setlength{\tabcolsep}{3pt}
\begin{tabular}{@{}lccc@{}}
\toprule
Predictions (full list) & official script & official geom. & true geom. \\
\midrule
Labels, claude-opus-5-5 & \RVStageLabFiveScript{} & \RVStageLabFiveRoi{} & \RVStageLabFiveYaw{} \\
Labels, claude-opus-5-6 & \RVStageLabSixScript{} & \RVStageLabSixRoi{} & \RVStageLabSixYaw{} \\
LiDAR detector, VLM labels & \RVStageLidVlmScript{} & \RVStageLidVlmRoi{} & \RVStageLidVlmYaw{} \\
LiDAR detector, human labels & \RVStageLidHumanScript{} & \RVStageLidHumanRoi{} & \RVStageLidHumanYaw{} \\
Radar detector, VLM labels & \RVStageRadVlmScript{} & \RVStageRadVlmRoi{} & \RVStageRadVlmYaw{} \\
Radar detector, human labels & \RVStageRadHumanScript{} & \RVStageRadHumanRoi{} & \RVStageRadHumanYaw{} \\
\bottomrule
\end{tabular}
\end{table}

%% file: tables/tab_heldout.tex
\begin{table}[t]
\caption{Exemplars, sensors and structure on the held-out subsets}
\label{tab:heldout}
\centering\footnotesize\setlength{\tabcolsep}{2.5pt}
\begin{tabular}{@{}lcc@{}}
\toprule
 & claude-opus-5-5 & claude-opus-5-6 \\
\midrule
\multicolumn{3}{@{}l}{\textit{(a) KITTI-holdout140, Car BEV, \OSKHCarGT{} GT}} \\
Zero-shot & \OSKHFiveKzero{} {\scriptsize \OSKHFiveKzeroCI{}} & \OSKHSixKzero{} {\scriptsize \OSKHSixKzeroCI{}} \\
3-shot & \OSKHFiveKthree{} {\scriptsize \OSKHFiveKthreeCI{}} & \OSKHSixKthree{} {\scriptsize \OSKHSixKthreeCI{}} \\
3-shot $-$ zero-shot & H-F1, Table~\ref{tab:confirmatory} & \OSKHSixKthreeMinusKzero{} {\scriptsize \OSKHSixKthreeMinusKzeroCI{}} \\
\midrule
\multicolumn{3}{@{}l}{\textit{(b) K-Radar-test, zero-shot, Sedan BEV, \OSRKSedGT{} GT}} \\
Cam+Radar & \OSRKFiveCR{} {\scriptsize \OSRKFiveCRCI{}} & \OSRKSixCR{} {\scriptsize \OSRKSixCRCI{}} \\
Cam+LiDAR & \OSRKFiveCL{} {\scriptsize \OSRKFiveCLCI{}} & \OSRKSixCL{} {\scriptsize \OSRKSixCLCI{}} \\
Cam+LiDAR+Radar & \OSRKFiveCRL{} {\scriptsize \OSRKFiveCRLCI{}} & \OSRKSixCRL{} {\scriptsize \OSRKSixCRLCI{}} \\
Adding LiDAR & H-S1, Table~\ref{tab:confirmatory} & \OSRKSixAddLidar{} {\scriptsize \OSRKSixAddLidarCI{}} \\
Adding radar & H-S2, Table~\ref{tab:confirmatory} & \OSRKSixAddRadar{} {\scriptsize \OSRKSixAddRadarCI{}} \\
\midrule
\multicolumn{3}{@{}l}{\textit{(c) K-Radar-test, Sedan 3D / BEV, \SubRTSedanGT{} GT}} \\
Verify-only & \RTJudgeOnlyConfOffSedThreeD{} / \RTJudgeOnlyConfOffSedBEV{} & \OSPJudgeOnlyConfSedThreeD{} / \OSPJudgeOnlyConfSedBEV{} \\
PVR & \RTOursOffSedThreeD{} / \RTOursOffSedBEV{} & \OSPOursSedThreeD{} / \OSPOursSedBEV{} \\
DirectDraw (pipeline panels) & \RTFreeDetOffSedThreeD{} / \RTFreeDetOffSedBEV{} & \OSPFreeDetSedThreeD{} / \OSPFreeDetSedBEV{} \\
PVR $-$ DirectDraw, 3D & H3, Table~\ref{tab:confirmatory} & \OSPHthree{} {\scriptsize \OSPHthreeCI{}} \\
\bottomrule
\end{tabular}
\\[2pt]\parbox{\columnwidth}{\scriptsize AP$_{\mathrm{R40}}$@0.7 in (a), official geometry and IoU 0.5 in (b) and (c). The claude-opus-5-6 column is an exploratory replication with the same requests or recipe.}
\end{table}

%% file: sections/6_limitations.tex
\section{Limitations}\label{sec:limitations}

For claude-opus-5-6, only the zero-shot level, the gap to its predecessor and the redraw gain on KITTI rest on pre-specified tests, whose time stamps are our own; the results on heights and detectors are exploratory.
Both datasets are public, so pre-training exposure is possible: on left--right mirrored scenes the AP changed by \OSRMirrorMinusFirst{} \OSRMirrorMinusFirstCI{}, so neither exposure nor a left--right asymmetry of the model can be excluded.
Every arm is one generation of one vendor's model, tied to a dated id, so nothing follows about VLMs in general.
We analyze cars. Bus or Truck BEV AP on K-Radar was only \OSRTSixBot{} (\OSRTBotGT{} GT), so the results do not extend to vehicles in general.
The K-Radar reference boxes are drawn on LiDAR and include objects without radar returns~\cite{rtnhplus}; adding LiDAR therefore partly measures agreement with the reference sensor.
The 2D-prompt baseline is our implementation of one recipe: SLF itself optimizes shape and pose jointly, so nothing follows about published systems. Human annotation or review time was not measured.

%% file: sections/7_conclusion.tex
\section{Conclusion}\label{sec:conclusion}
DirectDraw obtains 3D car labels from a general-purpose VLM without object proposals, which let us ask which corrections of such labels reach a detector.
On KITTI, side-view refinement improved both annotation quality and detector accuracy, whereas the zoomed redraw improved the footprints without a detectable gain in the detector. The side-view step also improved the labels of a 2D-prompt baseline, whose footprints were less accurate than those of DirectDraw; we detected no corresponding lead in the detector.
The accuracy belongs to one model version: its predecessor stayed far below it on identical requests, and a clear gap to manual labels remains.
When \OSSPHumanHundredN{} manually labeled frames were available, self-training outperformed the tested strategy of mixing manual and DirectDraw labels.
For the setting tested here, KITTI cars and SECOND, this suggests using additional VLM calls for heights before redrawing footprints, and judging a label correction by the trained detector as well as by label AP.
Whether these annotations reduce human review time, how VLM and manual labels are best combined, and which vertical reference suits K-Radar remain open.

%% file: sections/8_genai.tex
\section*{Acknowledgment: Use of Generative AI}
Claude Code (Anthropic) and Codex (OpenAI) were used to assist with code development and manuscript editing.

%% file: bstctl.bib
@IEEEtranBSTCTL{IEEEexample:BSTcontrol,
  CTLuse_forced_etal       = "yes",
  CTLmax_names_forced_etal = "6",
  CTLnames_show_etal       = "1"
}


%% file: refs.bib
@inproceedings{openannotate3d,
  author        = {Yijie Zhou and Likun Cai and Xianhui Cheng and Zhongxue Gan and Xiangyang Xue and Wenchao Ding},
  title         = {{OpenAnnotate3D}: Open-Vocabulary Auto-Labeling System for Multi-modal {3D} Data},
  booktitle     = {Proc. IEEE Int. Conf. Robotics and Automation (ICRA)},
  pages         = {9086--9092},
  year          = {2024},
  doi           = {10.1109/ICRA57147.2024.10610779},
  eprint        = {2310.13398},
  archivePrefix = {arXiv}
}

@inproceedings{openbox,
  author        = {In-Jae Lee and Mungyeom Kim and Kwonyoung Ryu and Pierre Musacchio and Jaesik Park},
  title         = {{OpenBox}: Annotate Any Bounding Boxes in {3D}},
  booktitle     = {Advances in Neural Information Processing Systems (NeurIPS)},
  pages         = {39317--39339},
  year          = {2025},
  doi           = {10.52202/085713-1175},
  eprint        = {2512.01352},
  archivePrefix = {arXiv}
}

@inproceedings{chen2026vlmdims,
  author        = {Steven Chen and Shivesh Khaitan and Nemanja Djuric},
  title         = {Improving {3D} Labeling in Self-Driving by Inferring Vehicle Information using Vision Language Models},
  booktitle     = {Proc. IEEE Intelligent Vehicles Symposium (IV)},
  year          = {2026},
  eprint        = {2605.21747},
  archivePrefix = {arXiv}
}

@inproceedings{vespa,
  author        = {Levente Tempfli and Esteban Rivera and Markus Lienkamp},
  title         = {{VESPA}: Open-World Auto-Labeling for {3D} Object Detection in Autonomous Driving},
  booktitle     = {Proc. IEEE/CVF Conf. Computer Vision and Pattern Recognition (CVPR) Findings},
  pages         = {960--969},
  year          = {2026},
  doi           = {10.1109/CVPRF71909.2026.00097},
  eprint        = {2507.20397},
  archivePrefix = {arXiv}
}

@article{ma2026vlmval,
  author        = {Yalong Ma and Ziying Yao and Xuan Liu and Zhongxia Xiong and Xiaozheng He and Xinkai Wu},
  title         = {Efficient {3D} Object Annotation via Vision-Derived {Pseudo-LiDAR} and Vision Language Model ({VLM}) Validation},
  journal       = {Transportation Research Part C: Emerging Technologies},
  volume        = {182},
  pages         = {105429},
  year          = {2026},
  doi           = {10.1016/j.trc.2025.105429}
}

@article{sam3d,
  author        = {Dingyuan Zhang and Dingkang Liang and Hongcheng Yang and Zhikang Zou and Xiaoqing Ye and Zhe Liu and Xiang Bai},
  title         = {{SAM3D}: Zero-Shot {3D} Object Detection via Segment Anything Model},
  journal       = {Science China Information Sciences},
  volume        = {67},
  number        = {4},
  year          = {2024},
  doi           = {10.1007/s11432-023-3943-6},
  eprint        = {2306.02245},
  archivePrefix = {arXiv},
  note          = {article number 149101}
}

@inproceedings{vlmgrounder,
  author        = {Runsen Xu and Zhiwei Huang and Tai Wang and Yilun Chen and Jiangmiao Pang and Dahua Lin},
  title         = {{VLM-Grounder}: A {VLM} Agent for Zero-Shot {3D} Visual Grounding},
  booktitle     = {Proc. Conf. Robot Learning (CoRL)},
  year          = {2024},
  eprint        = {2410.13860},
  archivePrefix = {arXiv}
}

@misc{gpt4v_ad,
  author        = {Licheng Wen and Xuemeng Yang and Daocheng Fu and Xiaofeng Wang and Pinlong Cai and Xin Li and Tao Ma and Yingxuan Li and Linran Xu and Dengke Shang and others},
  title         = {On the Road with {GPT-4V(ision)}: Early Explorations of Visual-Language Model on Autonomous Driving},
  howpublished  = {arXiv preprint arXiv:2311.05332},
  year          = {2023},
  eprint        = {2311.05332},
  archivePrefix = {arXiv}
}

@inproceedings{cubellm,
  author        = {Jang Hyun Cho and Boris Ivanovic and Yulong Cao and Edward Schmerling and Yue Wang and Xinshuo Weng and Boyi Li and Yurong You and Philipp Kr{\"a}henb{\"u}hl and Yan Wang and others},
  title         = {Language-Image Models with {3D} Understanding},
  booktitle     = {Proc. Int. Conf. Learning Representations (ICLR)},
  year          = {2025},
  eprint        = {2405.03685},
  archivePrefix = {arXiv}
}

@inproceedings{sam,
  author        = {Alexander Kirillov and Eric Mintun and Nikhila Ravi and Hanzi Mao and Chloe Rolland and Laura Gustafson and Tete Xiao and Spencer Whitehead and Alexander C. Berg and Wan-Yen Lo and others},
  title         = {Segment Anything},
  booktitle     = {Proc. IEEE/CVF Int. Conf. Computer Vision (ICCV)},
  pages         = {3992--4003},
  year          = {2023},
  doi           = {10.1109/ICCV51070.2023.00371},
  eprint        = {2304.02643},
  archivePrefix = {arXiv}
}

@inproceedings{qi2021offboard,
  author        = {Charles R. Qi and Yin Zhou and Mahyar Najibi and Pei Sun and Khoa Vo and Boyang Deng and Dragomir Anguelov},
  title         = {Offboard {3D} Object Detection from Point Cloud Sequences},
  booktitle     = {Proc. IEEE/CVF Conf. Computer Vision and Pattern Recognition (CVPR)},
  pages         = {6130--6140},
  year          = {2021},
  doi           = {10.1109/CVPR46437.2021.00607},
  eprint        = {2103.05073},
  archivePrefix = {arXiv}
}

@inproceedings{kradar,
  author        = {Dong-Hee Paek and Seung-Hyun Kong and Kevin Tirta Wijaya},
  title         = {{K-Radar}: {4D} Radar Object Detection for Autonomous Driving in Various Weather Conditions},
  booktitle     = {Advances in Neural Information Processing Systems (NeurIPS), Datasets and Benchmarks Track},
  volume        = {35},
  pages         = {3819--3829},
  year          = {2022},
  doi           = {10.52202/068431-0276},
  eprint        = {2206.08171},
  archivePrefix = {arXiv}
}

@article{rtnhplus,
  author        = {Seung-Hyun Kong and Dong-Hee Paek and Sangjae Cho},
  title         = {{RTNH+}: Enhanced {4D} Radar Object Detection Network using Combined {CFAR}-based Two-level Preprocessing and Vertical Encoding},
  journal       = {IEEE Transactions on Intelligent Vehicles},
  volume        = {10},
  number        = {2},
  pages         = {1427--1440},
  year          = {2025},
  doi           = {10.1109/TIV.2024.3428696},
  eprint        = {2310.17659},
  archivePrefix = {arXiv}
}

@inproceedings{sun2024autolabel,
  author        = {Min-Hyeok Sun and Dong-Hee Paek and Seung-Hyun Song and Seung-Hyun Kong},
  title         = {Efficient {4D} Radar Data Auto-labeling Method using {LiDAR}-based Object Detection Network},
  booktitle     = {Proc. IEEE Intelligent Vehicles Symposium (IV)},
  pages         = {2616--2621},
  year          = {2024},
  doi           = {10.1109/IV55156.2024.10588669},
  eprint        = {2407.04709},
  archivePrefix = {arXiv}
}

@article{vod,
  author        = {Andras Palffy and Ewoud Pool and Srimannarayana Baratam and Julian F. P. Kooij and Dariu M. Gavrila},
  title         = {Multi-Class Road User Detection With 3+1D Radar in the {View-of-Delft} Dataset},
  journal       = {IEEE Robotics and Automation Letters},
  volume        = {7},
  number        = {2},
  pages         = {4961--4968},
  year          = {2022},
  doi           = {10.1109/LRA.2022.3147324}
}

@inproceedings{blink,
  author        = {Xingyu Fu and Yushi Hu and Bangzheng Li and Yu Feng and Haoyu Wang and Xudong Lin and Dan Roth and Noah A. Smith and Wei-Chiu Ma and Ranjay Krishna},
  title         = {{BLINK}: Multimodal Large Language Models Can See but Not Perceive},
  booktitle     = {Proc. European Conf. Computer Vision (ECCV)},
  pages         = {148--166},
  year          = {2024},
  doi           = {10.1007/978-3-031-73337-6_9},
  eprint        = {2404.12390},
  archivePrefix = {arXiv}
}

@inproceedings{qspatial,
  author        = {Yuan-Hong Liao and Rafid Mahmood and Sanja Fidler and David Acuna},
  title         = {Reasoning Paths with Reference Objects Elicit Quantitative Spatial Reasoning in Large Vision-Language Models},
  booktitle     = {Proc. Conf. Empirical Methods in Natural Language Processing (EMNLP)},
  pages         = {17028--17047},
  year          = {2024},
  doi           = {10.18653/v1/2024.emnlp-main.947},
  eprint        = {2409.09788},
  archivePrefix = {arXiv}
}

@misc{som,
  author        = {Jianwei Yang and Hao Zhang and Feng Li and Xueyan Zou and Chunyuan Li and Jianfeng Gao},
  title         = {{Set-of-Mark} Prompting Unleashes Extraordinary Visual Grounding in {GPT-4V}},
  howpublished  = {arXiv preprint arXiv:2310.11441},
  year          = {2023},
  eprint        = {2310.11441},
  archivePrefix = {arXiv}
}

@inproceedings{kitti,
  author        = {Andreas Geiger and Philip Lenz and Raquel Urtasun},
  title         = {Are We Ready for Autonomous Driving? The {KITTI} Vision Benchmark Suite},
  booktitle     = {Proc. IEEE Conf. Computer Vision and Pattern Recognition (CVPR)},
  pages         = {3354--3361},
  year          = {2012},
  doi           = {10.1109/CVPR.2012.6248074}
}

@inproceedings{pointpillars,
  author        = {Alex H. Lang and Sourabh Vora and Holger Caesar and Lubing Zhou and Jiong Yang and Oscar Beijbom},
  title         = {{PointPillars}: Fast Encoders for Object Detection from Point Clouds},
  booktitle     = {Proc. IEEE/CVF Conf. Computer Vision and Pattern Recognition (CVPR)},
  pages         = {12689--12697},
  year          = {2019},
  doi           = {10.1109/CVPR.2019.01298},
  eprint        = {1812.05784},
  archivePrefix = {arXiv}
}

@article{second,
  author        = {Yan Yan and Yuxing Mao and Bo Li},
  title         = {{SECOND}: Sparsely Embedded Convolutional Detection},
  journal       = {Sensors},
  volume        = {18},
  number        = {10},
  pages         = {3337},
  year          = {2018},
  doi           = {10.3390/s18103337}
}

@inproceedings{monodis,
  author        = {Andrea Simonelli and Samuel Rota Rota Bul{\`o} and Lorenzo Porzi and Manuel L{\'o}pez-Antequera and Peter Kontschieder},
  title         = {Disentangling Monocular {3D} Object Detection},
  booktitle     = {Proc. IEEE/CVF Int. Conf. Computer Vision (ICCV)},
  pages         = {1991--1999},
  year          = {2019},
  doi           = {10.1109/ICCV.2019.00208},
  eprint        = {1905.12365},
  archivePrefix = {arXiv}
}

@article{holm1979,
  author        = {Sture Holm},
  title         = {A Simple Sequentially Rejective Multiple Test Procedure},
  journal       = {Scandinavian Journal of Statistics},
  volume        = {6},
  number        = {2},
  pages         = {65--70},
  year          = {1979},
  doi           = {10.2307/4615733}
}

@article{efron1979,
  author        = {Bradley Efron},
  title         = {Bootstrap Methods: Another Look at the Jackknife},
  journal       = {The Annals of Statistics},
  volume        = {7},
  number        = {1},
  pages         = {1--26},
  year          = {1979},
  doi           = {10.1214/aos/1176344552}
}

@article{field2007cluster,
  author        = {Christopher A. Field and Alan H. Welsh},
  title         = {Bootstrapping Clustered Data},
  journal       = {Journal of the Royal Statistical Society: Series B (Statistical Methodology)},
  volume        = {69},
  number        = {3},
  pages         = {369--390},
  year          = {2007},
  doi           = {10.1111/j.1467-9868.2007.00593.x}
}

@article{nosek2018prereg,
  author        = {Brian A. Nosek and Charles R. Ebersole and Alexander C. DeHaven and David T. Mellor},
  title         = {The Preregistration Revolution},
  journal       = {Proceedings of the National Academy of Sciences},
  volume        = {115},
  number        = {11},
  pages         = {2600--2606},
  year          = {2018},
  doi           = {10.1073/pnas.1708274114}
}

@misc{mmdet3d,
  author        = {{MMDetection3D Contributors}},
  title         = {{MMDetection3D}: {OpenMMLab} Next-Generation Platform for General {3D} Object Detection},
  howpublished  = {\url{https://github.com/open-mmlab/mmdetection3d}},
  year          = {2020}
}

@inproceedings{slf,
  author        = {Jianhao Li and Tianyu Sun and Zhongdao Wang and Enze Xie and Bailan Feng and Hongbo Zhang and Ze Yuan and Ke Xu and Jiaheng Liu and Ping Luo},
  title         = {Segment, Lift and Fit: Automatic {3D} Shape Labeling from {2D} Prompts},
  booktitle     = {European Conference on Computer Vision (ECCV)},
  year          = {2024},
  eprint        = {2407.11382},
  archivePrefix = {arXiv}
}

@misc{boprefer,
  author        = {Tomas Hodan and Vineet Bhat and Martin Sundermeyer and Jonathan Tremblay and Yash Patel and M{\'e}d{\'e}ric Fourmy and Stephen Tyree and Junwen Huang and Varun Burde and Martin C{\'i}fka and Eric Brachmann and Vincent Lepetit and Stan Birchfield and Jiri Matas and Carsten Rother},
  title         = {{BOP-Refer}: Benchmark for Monocular {3D} and {2D} Object Grounding},
  howpublished  = {arXiv:2611.34862},
  year          = {2026},
  eprint        = {2611.34862},
  archivePrefix = {arXiv}
}

@misc{qwen3vl,
  author        = {Shuai Bai and Yuxuan Cai and Ruizhe Chen and Keqin Chen and Xionghui Chen and Zesen Cheng and Lianghao Deng and Wei Ding and Chang Gao and Chunjiang Ge and others},
  title         = {{Qwen3-VL} Technical Report},
  howpublished  = {arXiv:2511.21631},
  year          = {2025},
  eprint        = {2511.21631},
  archivePrefix = {arXiv}
}

@inproceedings{avod,
  author        = {Jason Ku and Melissa Mozifian and Jungwook Lee and Ali Harakeh and Steven L. Waslander},
  title         = {Joint {3D} Proposal Generation and Object Detection from View Aggregation},
  booktitle     = {Proc. IEEE/RSJ Int. Conf. Intelligent Robots and Systems (IROS)},
  year          = {2018},
  eprint        = {1712.02294},
  archivePrefix = {arXiv}
}
